\documentclass[10pt,twocolumn,letterpaper]{article}

\usepackage[pagenumbers]{cvpr} 

\definecolor{cvprblue}{rgb}{0.21,0.49,0.74}
\usepackage[pagebackref,breaklinks,colorlinks,allcolors=cvprblue]{hyperref}
\usepackage{graphicx}
\usepackage{cuted}
\usepackage{caption}
\usepackage{makecell}
\usepackage{colortbl}
\usepackage{algorithm}
\usepackage{algpseudocode}
\usepackage{booktabs}
\usepackage{wrapfig}

\title{Reshaping RoPE Phase of Sink Frames for Consistent Autoregressive Video Generation}

\author{
Shuai Ma$^{1}$ \quad
Lei Tu$^{1}$ \quad
Nanxing Hu$^{1}$ \quad
Hongyu Li$^{2}$\\
Zhuoliang Kang$^{2}$ \quad
Xiaoming Wei$^{2,\dagger}$ \quad
Guoliang Kang$^{1,\dagger}$\\[0.5em]
$^{1}$Beihang University \qquad
$^{2}$Meituan\\[0.3em]
{\small $^{\dagger}$Corresponding authors.}
}

\begin{document}
\maketitle
\begin{strip}
    \centering
    \includegraphics[width=\linewidth]{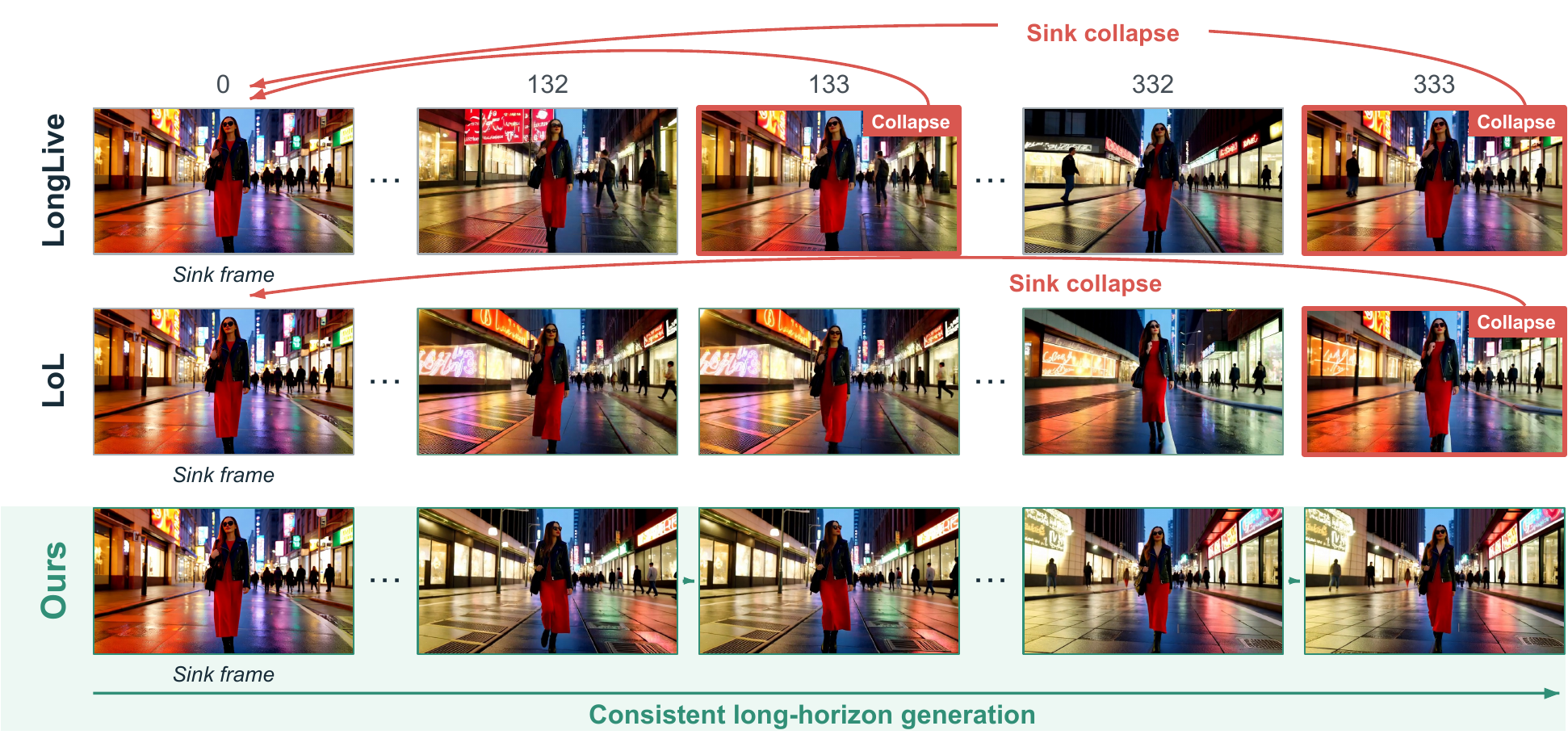}
    \vspace{-6mm}
    \captionof{figure}{\textbf{RePhase RoPE eliminates sink collapse for temporally consistent video generation.} Autoregressive video models with sink frames can exhibit sink collapse over long horizons, where the generated content abruptly reverts to the sink frames at certain times. (1st row). Previous methods such as LoL cannot fully eliminate collapse (2nd row). In contrast, our method (3rd row) avoids collapse, preserving long-horizon consistency. Red boxes highlight sink collapse events. Numbers denote latent frame indices.}
    \label{fig:teaser} 
\end{strip}

\begin{abstract}
Sink frames are introduced in autoregressive video generation models to mitigate quality degradation and maintain long-horizon consistency. However, it can also induce sink collapse, where the generated content abruptly reverts to the sink frames at certain times.
Previous investigation reveals that this phenomenon is caused by multiple attention heads simultaneously assigning excessive attention to sink frames as temporal RoPE phases evolve.
They apply heuristic rules to RoPE encoding to disturb head-wise attention alignment or simply fix the relative distance.  
However, these methods fail to solve sink collapse in a principled way, leading to incomplete collapse mitigation or worse generation quality/consistency.
In this paper, we first formulate the sink-collapse mitigation as a minimax optimization problem, i.e.,
minimizing the maximum head-aggregated query-sink attention across time.
We further have two observations which make optimization solving feasible: within each temporal component, without applying RoPE, 
1) the angle between Query and Key of sink frame remains largely consistent, whether across attention heads or across time, and 
2) the norms of Query vary little across time.
Moreover, we find that a small set of high-frequency temporal RoPE components dominates sink collapse and repeating the lowest temporal frequency within the remaining temporal RoPE components helps improve consistency.
Thus, we propose ``RePhase RoPE'', which consists of two operations to RoPE: 
1) for high-frequency components, we construct head-wise offsets to reshape RoPE phase of Keys from each head to realize the optimum of the constructed minimax objective; 
2) for low-frequency components, we apply frequency repetition.
Extensive experiments show that our method eliminates sink collapse while improving generation quality/consistency, outperforming previous state-of-the-art methods. 
\end{abstract}    
\section{Introduction}
\label{sec:intro}
Autoregressive video generation models generate video content chunk by chunk, making long-horizon generation feasible. However,  
as each newly generated frame becomes part of the context for subsequent generation, the error or inconsistency at a certain step may accumulate during subsequent generation, leading to quality degradation. 
A typical solution~\citep{longlive, RollingForcing} is to treat several initial frames as persistent sink frames and maintain their Keys and Values in the cache. During generation, the current chunk may attend to cached embeddings of sink frames to extract consistent content information. However, these models also exhibit a failure mode: at certain times, the generated content may abruptly revert to the appearance of the sink frames, severely disrupting temporal consistency. This unexpected phenomenon is known as \emph{sink collapse}. Sink collapse~\cite{LoL} can be attributed to multiple attention heads simultaneously assigning excessive attention to sink frames as temporal RoPE phases evolve, which means current generation overly relies on the content of sink frames.

Typical previous works attempt to modify the RoPE encoding design to mitigate the sink collapse issue, either by disturbing the attention alignment across heads~\cite{LoL} or simply fixing the relative distance~\cite{DeepForcing, InfinityRoPE}. However, these methods are usually based on heuristic rules, leading to incomplete collapse mitigation~\cite{LoL} or worse generation quality/consistency~\cite{DeepForcing, InfinityRoPE}.
For example, typical previous work LoL~\citep{LoL} introduces head-wise RoPE base jitter, randomly assigning each attention head a different RoPE base wavelength to disturb the head-wise attention alignment. However, as RoPE phase continues to evolve during generation, it is still possible that all heads pay large attention to sink frames in future and then sink collapse occurs.

In this paper, we investigate the sink collapse issue in a principled way, formulating sink collapse mitigation as a minimax optimization objective. Specifically, we aim to minimize the maximum head-aggregated query-sink attention over time.  
Directly solving this optimization problem is intractable, as Queries are different across different attention heads and across different time. Fortunately, we observe two phenomena that help make the optimization solving feasible. Within each temporal component: 
1) the angle between Query and Key of sink frame remains largely consistent, whether across different attention heads or across different time;
2) the norm of Query varies little across different time.
Thus, we treat the angle between Query and Key of sink frame and the norm of Query as constants across time to simplify the optimization objective. 
Finally, we construct head-wise offsets to reshape RoPE phase of Keys from each head to realize the optimum of the constructed minimax objective.
Although applying these offsets to all temporal RoPE components eliminates sink collapse, it causes a slight quality degradation during long-horizon generation. Our further analysis shows that the contributions to sink collapse are unevenly distributed across temporal RoPE components, with a small set of high-frequency RoPE components dominating this phenomenon. For the remaining RoPE components, we find that repeating the lowest temporal frequency across them effectively improves long-horizon consistency.

Based on these findings, we propose \emph{RePhase RoPE}, a training-free method that mitigates the sink collapse and improves long-horizon generation consistency in autoregressive video generation.
RePhase RoPE consists of two operations, \emph{i.e.,}
for temporal RoPE components with high frequency, we apply temporal offsets to reshape the phase of sink Keys;
for temporal RoPE components with low frequency, we apply frequency repetition.
Extensive experiments show that our method effectively eliminates sink collapse while improving long-horizon consistency and visual quality.

Our contributions can be summarized as follows:
\begin{itemize}
\item
We formulate sink collapse mitigation as a minimax optimization problem. Based on our observations, we simplify the optimization objective and derive the optimal solution for the optimization objective.

\item
We propose RePhase RoPE to mitigate sink collapse and improve generation consistency.
RePhase RoPE consists of two operations, \emph{i.e.,} high-frequency RoPE phase reshaping and low-frequency RoPE frequency repetition.
Our method is training free and easy to implement.

\item
Extensive experiments and ablation studies show that our method eliminates sink collapse while improving long-horizon consistency and visual quality, outperforming previous state-of-the-art methods.
\end{itemize}
\section{Related work}
\label{sec:related_work}
\noindent\textbf{Autoregressive Video Generation}
Early video diffusion models use U-Nets~\citep{UNet, VideoDiffudionModels, StableVideoDiffusion}, while recent models adopt diffusion transformers (DiT)~\citep{DiT} for high-fidelity generation~\citep{wan2.1, hunyuanvideo, cogvideox, Sora, Seedance2.0, longcat-video}. Full bidirectional attention scales quadratically with sequence length, making long-horizon generation expensive. Autoregressive (AR) models generate videos sequentially and can use KV caching for efficient streaming. Diffusion Forcing and Rolling Diffusion assign different noise levels to frames for sequential denoising~\citep{DiffusionForcing, RollingDiffusion}. CausVid~\citep{CausVid} and subsequent methods build on distribution matching distillation (DMD)~\citep{DMD, DMD2} to obtain few-step or one-step AR generators~\citep{SelfForcing, CausalForcing, OneForcing}. Recent work also extends AR video diffusion to long-horizon generation~\citep{longlive, RollingForcing, SelfForcing++, helios}. However, errors can accumulate as generated frames condition future predictions, degrading visual quality and long-horizon consistency.

\noindent\textbf{Long-Horizon Consistency in Autoregressive Video Generation}
Inspired by attention sinks in language models~\citep{StreamingLLM}, video generation models retain initial frames as persistent sink frames to provide a stable anchor~\citep{longlive, RollingForcing, MotionStream}. However, sink frames can induce sink collapse, which LoL~\citep{LoL} mitigates using head-wise RoPE base jitter. Other methods refine how historical context is retained and used~\citep{InfinityRoPE, DeepForcing, PackForcing, RelaxForcing, dysink, HeadForcing}. Reward Forcing~\citep{RewardForcing} updates sink frame tokens using an exponential moving average (EMA), while MemRoPE~\citep{MemRoPE} combines long- and short-term EMA memory tokens with online RoPE indexing. For interactive generation, scene memory~\citep{EchoForcing} and anchor-guided re-cache~\citep{AnchorForcing} preserve context across prompt switches.

\noindent\textbf{Positional Embedding for Video Generation}
Positional embeddings in language and vision transformers~\cite{AttentionIsAllYouNeed, Bert, GPT-1, ViT} include relative position representations~\citep{shaw-Relative-Position-Representations} and rotary position embeddings (RoPE)~\citep{RoPE}. Methods for extending language-model contexts adjust positional indices or RoPE frequencies through interpolation and frequency scaling~\citep{PI, NTK-Aware, YaRN, LongRoPE}. Video generation models usually adopt 3D RoPE to encode spatial and temporal positions. For length extrapolation, RIFLEx~\citep{RIFLEx} reduces an intrinsic temporal frequency to mitigate repetition in bidirectional video diffusion transformers, while FLEX~\citep{FLEX} adjusts temporal RoPE frequencies for AR generation.
\section{Method}
\label{sec:method}
\subsection{Preliminaries}
\label{sec:preliminaries}
\noindent\textbf{Temporal RoPE in autoregressive video generation.}
Typical autoregressive video generation models adopt 3D rotary position embeddings (RoPE)~\citep{RoPE} to encode spatial and temporal positional information in attention mechanism. 
Each Query/Key embedding (denoted by $\bar{Q}$/$\bar{K}$) can be split into two parts, and spatial and temporal RoPE are applied to different parts, respectively, \emph{i.e.,} $\bar{Q}=[Q, \tilde{Q}]$ and $\bar{K}=[K, \tilde{K}]$, where $Q$ and $\tilde{Q}$ denote parts operated by temporal and spatial RoPE respectively. In this paper, we focus on temporal RoPE as it relates to the temporal encoding.

RoPE consists of different components with different frequencies. 
For the temporal RoPE, suppose that we have $P$ components, the frequency for each component $i\in\{0,1, \cdots, P-1\}$ is 
\begin{align}
\omega_i=\theta^{-i/P}, \label{rope-freq} 
\end{align}
where $\theta$ is named the RoPE base wavelength. From Eq.~(\ref{rope-freq}), the frequency $\omega_i$ decreases as $i$ increases.

One RoPE component corresponds to two dimensions of Query/Key embedding. For example, the $i$-th temporal RoPE component is applied to the sub-vector $q_i$ which consists of the $2i$-th and $2i+1$-th dimension of $Q$. 

Formally, at time step $t$, we can represent each $q_i$ or $k_i$ in a complex plane. After applying the $i$-th temporal RoPE component to $q_i$ and $k_i$,  $q_i$ and $k_i$ are rotated by $R(t\omega_i)$, \emph{i.e.,}
\begin{align}
\hat{q}_{i} = R(t\omega_i) q_{i}, \quad 
\hat{k}_{i} = R(t\omega_i) k_{i}
\end{align}
where
\begin{equation}
R(t\omega_i)=
\begin{pmatrix}
\cos t\omega_i & -\sin t\omega_i\\
\sin t\omega_i & \cos t\omega_i
\end{pmatrix}.
\end{equation}

\noindent\textbf{Attention Revisiting.}
Attention weights are obtained by applying softmax to scaled query-key attention logits (dot-product between Query and Key), 
\emph{i.e.,}
$\text{Softmax}(\frac{{\bar{Q}}^T \bar{K}}{\sqrt{\lambda}})
$, where $\lambda$ denotes the dimension of Query and Key.
For attention head $h$, the logits aggregated from the temporal part of Query and Key is 
\begin{align}
\sum_{i=0}^{P-1}
\langle\hat q_{h,i}^{(t)},\hat k_{h,i}^{(s)}\rangle =\sum_{i=0}^{P-1}\|q_{h,i}^{(t)}\|_2\|k_{h,i}^{(s)}\|_2
\cos\bigl (\Phi_{h,i}(D)\bigr).
\label{eq-logits}
\end{align}
where $t$ and $s$ denote the frame indices, and $D=t-s$. 
$\phi^{(D)}_{h,i}$ is the angle between $k_{h,i}^{(s)}$ to $q_{h,i}^{(t)}$, 
and $\Phi_{h,i}(D)=D\omega_i+\phi^{(D)}_{h,i}$.
In autoregressive video generation, the Query of current chunk attends to the Key of sink frames in KV cache to extract consistent information.
The index $s$ of sink Key is fixed and $t$ increases as the generation proceeds.

\subsection{Minimax Optimization for Collapse Mitigation}
\label{minimax}
\begin{figure*}
    \centering
    \includegraphics[width=\linewidth]{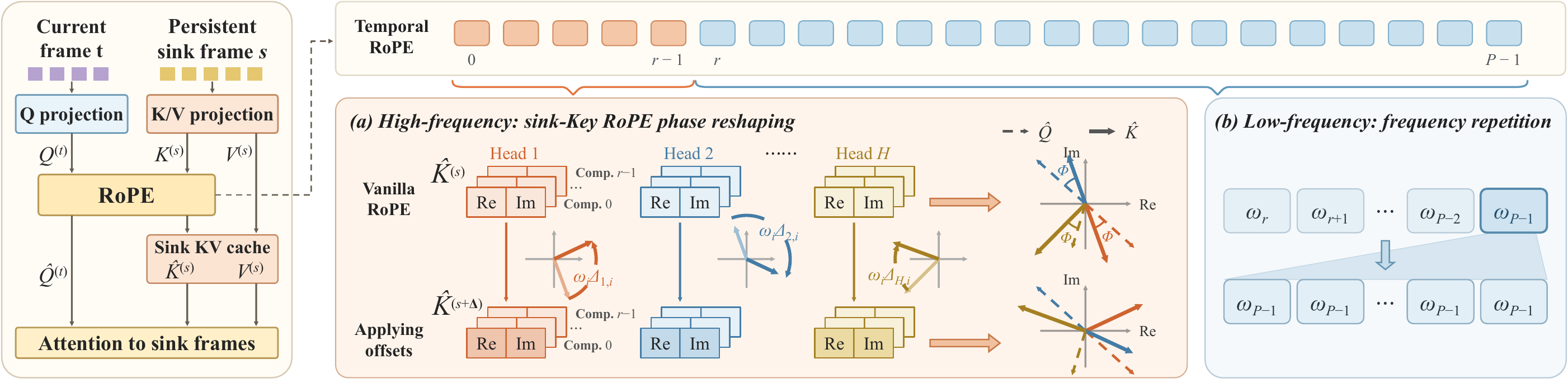}
    \caption{\textbf{Overview of RePhase RoPE.} (a) For the high-frequency components that dominate the sink collapse, we construct head-wise temporal offsets for sink Keys to reach theoretical optimum of the minimax objective under the approximations $A_h^{(D)}\approx A_h$ and $\phi_h^{(D)}\approx\phi$. (b) For the remaining low-frequency components, we repeat the lowest native temporal frequency to improve long-horizon consistency.}
    \label{fig:overview}
\end{figure*}
Sink collapse in autoregressive video generation can be attributed to attention heads of current chunk simultaneously paying excessive attention to the sink frames, which means the total attention mass aggregated from different heads is unexpectedly high.
In this paper, we formulate a minimax optimization to adjust the temporal RoPE encoding to avoid simultaneous high sink attention across heads.

Typically, only if the sink attention logits from all attention heads are large, sink attention may be simultaneous high across heads.
Thus, firstly, to represent the strength of sink attention aggregated from different heads, we summarize the Query-Sink attention logits across different heads at a certain time (as sink frame index is fixed, $D$ actually represents the time), \emph{i.e.,} according to Eq.~(\ref{eq-logits}) 
\begin{align}
\sum_{i=0}^{P-1}F_i(D)
&=\sum_{i=0}^{P-1}\sum_{h=1}^{H}
\langle\hat q_{h,i}^{(t)},\hat k_{h,i}^{(s)}\rangle \nonumber \\ 
&= \sum_{i=0}^{P-1}\operatorname{Re}\!\left[
\sum_{h=1}^{H}A^{(D)}_{h,i}
e^{\mathrm{j}\Phi_{h,i}(D)}
\right],
\end{align}
where $H$ is the number of attention heads, $i$ denotes the index of sub-vector/RoPE component, $\operatorname{Re}[\cdot]$ denotes the real part, and 
\begin{equation}
A^{(D)}_{h,i}=\|q_{h,i}^{(t)}\|_2\|k_{h,i}^{(s)}\|_2.
\label{eq: A}
\end{equation}
As $D$ increases, $F_i(D)$ changes. If at a certain time $F_i(D)$ increases to a high level, sink collapse may occur.

Secondly, since each head's logits depends on $\Phi_{h,i}(D)$, we introduce head-wise temporal offsets to sink Keys to adjust these phases. Temporal RoPE rotates each sub-vector independently, allowing us to specify offsets separately for each component $i$. For the component $i$, an offset $\Delta_{h,i}$ additionally rotates $\hat{k}_i$ by $\omega_i\Delta_{h,i}$. The vanilla $F_i(D)$ becomes
\begin{equation}
F_i(D;\boldsymbol{\Delta_i})
=\operatorname{Re}\!\left[
\sum_{h=1}^{H}A^{(D)}_{h,i}
e^{\mathrm{j}[\Phi_{h,i}(D)-\omega_i\Delta_{h,i}]}
\right],
\label{eq:offset_aggregate_logit}
\end{equation}
where $\boldsymbol{\Delta_i}=(\Delta_{1,i},\cdots,\Delta_{H,i})$ is the vector of head-wise temporal offsets for this component. 

For each component $i$, we jointly optimize $\Delta_{h,i}$ to minimize the maximum $F_i(D;\boldsymbol{\Delta_i})$ over one complete temporal RoPE period $T_i=2\pi/\omega_i$:
\begin{equation}
J^\star_i=
\min_{\boldsymbol{\Delta_i}}
\max_{D\in(0,T_i]}
F_i(D;\boldsymbol{\Delta_i}).
\label{eq:minimax_objective}
\end{equation}
Through optimizing Eq.~(\ref{eq:minimax_objective}), the simultaneous high sink attention across heads can be effectively mitigated and thus sink collapse may be eliminated.
As each $J^\star_i$ can be independently optimized, we omit the index $i$ in the following sections for brevity, unless otherwise stated.

\subsection{Optimal Head-wise Temporal Offsets}
\label{sec:offsets}
Directly solving the minimax problem in Eq.~\eqref{eq:minimax_objective} is intractable, 
as naturally $A^{(D)}_{h}$ and $\phi^{(D)}_{h}$ are different across attention heads and over time.
Fortunately, we find two properties which help us simplify the objective (Eq.~\eqref{eq:minimax_objective}).  

Firstly, the norms of $\hat{q}^{(t)}_{h}$ vary little across time. As sink frame Keys $\hat{k}^{(s)}_{h}$ are fixed, the  $A_h^{(D)}$ remain relatively stable over time.  To demonstrate this, we measure the stability of $A_h^{(D)}$ to $D$ using the cosine similarity between $\mathbf{A}_h=[A_h^{(D_1)},\cdots,A_h^{(D_N)}]$ and $\mathbf{1}=[1, 1, \cdots, 1]$ (length equals $N$), \emph{i.e.,} for each head $h$,
\begin{equation}
S_h^{A}
=
\frac{
\sum_{D\in\mathcal{D}}A_h^{(D)}
}{
\sqrt{
N\sum_{D\in\mathcal{D}}(A_h^{(D)})^{2}
}
}
\in[0,1].
\label{eq:amplitude_stability}
\end{equation}
where $\mathcal{D}=\{D_1,\cdots,D_N\}$ contains the query-sink distances sampled during generation, with $N=|\mathcal{D}|$.

We find that the value of $S_h^{A}$ is quite high (\emph{e.g.,} 0.9998 on LongLive~\cite{longlive}), which means the direction of $\mathbf{A}_h$ is quite close to $\mathbf{1}$ and thus $A_h^{(D)}$ is quite stable to time variation. 

Secondly, $\phi_h^{(D)}$ remains largely consistent, whether across different heads and across different time. To demonstrate the stability of $\phi_h^{(D)}$ to $h$ and $D$, we measure the difference between pairwise $\phi$ with different $h$ or different $D$. 
\textcolor{black}{Considering the periodicity of the cosine function in Eq.~\eqref{eq-logits}, we design the similarity metric for $\phi$ as follows.} For stability across heads, 
\begin{equation}
R_D^{\mathrm{head}}
=
\sqrt{
\frac{1}{H^2}
\sum_{h=1}^{H}\sum_{h'=1}^{H}
\cos\!\left(
\phi^{(D)}_{h}-\phi^{(D)}_{h'}
\right)
}.
\label{eq:cross_head_alignment}
\end{equation}

For stability over time,
\begin{equation}
R_h^{\mathrm{time}}
=
\sqrt{
\frac{1}{N^2}
\sum_{D\in\mathcal{D}}\sum_{D'\in\mathcal{D}}
\cos\!\left(
\phi^{(D)}_{h}-\phi^{(D')}_{h}
\right)
}.
\label{eq:temporal_phase_stability}
\end{equation}
Both $R_D^{\mathrm{head}}$ and $R_h^{\mathrm{time}}$ are within $[0, 1]$.  We find that $R_D^{\mathrm{head}}$ and $R_h^{\mathrm{time}}$ are quite high
(\emph{i.e.,} 0.9117 and 0.9819), which means $\phi_h^{(D)}$ is quite stable to both head and time variations. 

Thus, we make the following approximation
\begin{equation}
A_h^{(D)}\approx A_h,\quad
\phi_h^{(D)}\approx\phi,\quad
\forall D\in\mathcal{D},\; h=1,\cdots,H.
\label{eq: approx-a-phi}
\end{equation}
The minimax objective then becomes
\begin{equation}
J^\star=
\min_{\boldsymbol{\Delta}}
\max_{D\in(0,T]}
\operatorname{Re}\!\left[
e^{\mathrm{j}\Phi(D)}
C(\boldsymbol{\Delta})
\right],
\label{eq:approximate_minimax_objective}
\end{equation}
where
\begin{equation}
C(\boldsymbol{\Delta})
=\sum_{h=1}^{H}A_{h}
e^{-\mathrm{j}\omega\Delta_{h}}.
\label{eq:offset_phase_sum}
\end{equation}

\noindent\textbf{Theoretical optimum of the minimax objective.}
Under the approximations in Eq.~\eqref{eq: approx-a-phi}, $\Phi(D)=D\omega+\phi$ varies a complete cycle as $D$ ranges over $(0,T]$. For specific $\boldsymbol{\Delta}$, 
\begin{align}
\max_{D\in(0,T]}
\operatorname{Re}\!\left[
e^{\mathrm{j}\Phi(D)}C(\boldsymbol{\Delta})
\right]
&=
\max_{\alpha\in(0,2\pi]}
\operatorname{Re}\!\left[
e^{\mathrm{j}\alpha}C(\boldsymbol{\Delta})
\right] \nonumber \\
&=
|C(\boldsymbol{\Delta})|.
\label{eq:period_maximum}
\end{align}
Thus,
\begin{equation}
J^\star =
\min_{\boldsymbol{\Delta}}
|C(\boldsymbol{\Delta})|.
\label{eq:minimax_magnitude}
\end{equation}

According to the triangle inequality, we have 
\begin{equation}
\begin{aligned}
|C(\boldsymbol{\Delta})|
&\geq A_{\max}
-\left|\sum_{h\neq h^\star}
A_h e^{-\mathrm{j}\omega\Delta_h}\right|\\
&\geq A_{\max}-\sum_{h\neq h^\star}A_h
=2A_{\max}-W,
\end{aligned}
\end{equation}
where $W=\sum_{h=1}^{H}A_h$, $A_{\max}=\max_h A_h$ and $h^\star=\arg \max_h A_h$. 
With $|C(\boldsymbol{\Delta})|\geq 0$, the optimal value is
\begin{equation}
{
J^*=\min_{\boldsymbol{\Delta}}
|C(\boldsymbol{\Delta})|
=\max\{2A_{\max}-W,\,0\}.
}
\label{eq:optimal_objective_value}
\end{equation}
Thus, the question is how we construct head-wise temporal offsets to satisfy Eq.~\eqref{eq:optimal_objective_value}.

\noindent \textbf{Constructing optimal temporal offsets.}
To construct the offsets, we divide the attention heads into three groups $\mathcal{G}_g$ ($g=1,2,3$) according to $A_h$ and assign the same temporal offset to heads within each group. We define the corresponding group phase as $\gamma_g=-\omega\Delta_h$ for $h\in\mathcal{G}_g$. For each group, we define
$B_g=\sum_{h\in\mathcal{G}_g}A_h$,
where $g\in\{1,2,3\}.$

We choose the groups and their phases $\gamma_{g}$ as follows to reach the theoretical minimum derived above.
When $2A_{\max}\leq W$, we construct $\mathcal{G}_1$ and $\mathcal{G}_2$ sequentially in the same way, \emph{e.g.,} for $\mathcal{G}_1$,
we rank current unassigned heads according to the value of $A_h$ in ascending order as $\{A_{(0)}, A_{(1)}, \cdots, A_{(h^m)}\}$. 
We set $\mathcal{G}_1=\{(h^m)\} \cup \{(0), (1), \cdots, (\tilde{h})\}$, where $\tilde{h}$ is the maximum 
index satisfying 
$A_{(h^m)}+\sum_{h'=0}^{\tilde{h}} A_{(h')} \le W/2$.
The remaining heads form $\mathcal{G}_3$. The group vectors can therefore form a closed triangle and attain $J^\star=0$. We choose the group phases as
\begin{equation}
\begin{aligned}
\gamma_1=0,\quad
\gamma_2&=
\arccos\!\left(
\frac{B_3^2-B_1^2-B_2^2}{2B_1B_2}
\right),\\
\gamma_3&=
\arg\!\left[-(B_1+B_2e^{\mathrm{j}\gamma_2})\right].
\end{aligned}
\label{eq:group_phases}
\end{equation}
When $2A_{\max}>W$, the head $h^*$ forms a separate group whose vector is placed opposite the other two, giving $J^\star=2A_{\max}-W$. We set $\mathcal{G}_1=\{h^\star\}$ and assign
\begin{equation}
\gamma_1=0,\quad \gamma_2=\gamma_3=\pi.
\end{equation}
For each head $h\in\mathcal{G}_g$, we set
\begin{equation}
\Delta_h^\star=-\frac{\gamma_g}{\omega}.
\label{eq:optimal_temporal_offsets}
\end{equation}
The complete construction and proof are provided in Appendix. For the instantiation of $A_h$, we compute $A_h$ as the mean value of $A_h^{(D)}$ from the initial generation steps before the sliding window is full and construct the corresponding temporal offsets. When the sliding window is full, we only need to apply these offsets once to the cached sink Keys by additionally rotating each  $\hat{k}_h$ by $\omega\Delta_h^\star$.

\subsection{RePhase RoPE}
\label{sec:replacement}

\begin{table*}[!tbp]
  \caption{\textbf{Comparison with sink-collapse mitigation methods in terms of sink collapse and generation quality on 75- and 100-second videos.} All methods are compared on the same fixed 128 prompts. SC denotes the Sink Collapse score. As LoL introduces randomness, its results are reported as mean $\pm$ standard deviation across five RoPE-base jitter seeds. Within each backbone and duration setting, \colorbox{blue!20}{best} and \colorbox{blue!8}{second-best} shading denote the best and second-best results, respectively. LoL is ranked by its mean scores.}
  \label{tab:main_collapse}
  \centering
  \small
  \begingroup
  \setlength{\tabcolsep}{3.2pt}
  \resizebox{\textwidth}{!}{%
  \begin{tabular}{lcccccccc}
    \hline
    & \multicolumn{2}{c}{Sink Collapse} & \multicolumn{6}{c}{Generation Quality} \\
    \cline{2-3}\cline{4-9}
    \makecell[b]{Method} & \makecell[c]{SC\\ Avg $\downarrow$} & \makecell[c]{SC\\ Max $\downarrow$} & \makecell[c]{Subject\\ Consistency$\uparrow$} & \makecell[c]{Background\\ Consistency$\uparrow$} & \makecell[c]{Aesthetic\\ Quality $\uparrow$} & \makecell[c]{Motion\\ Smoothness $\uparrow$} & \makecell[c]{Imaging\\ Quality $\uparrow$} & \makecell[c]{Dynamic\\ Degree$\uparrow$}  \\
    \hline
    \multicolumn{9}{c}{\cellcolor{gray!10}\textbf{\textit{Results on LongLive}}} \\
    \hline
    \multicolumn{9}{c}{\textbf{75 seconds}} \\
    \hline
    Vanilla & 28.06 & 108.52 & 97.84 & 96.69 & \cellcolor{blue!8}59.33 & 98.94 & 69.71 & \cellcolor{blue!20}\textbf{39.68} \\
    NTK & 16.62 & 58.74 & \cellcolor{blue!8}98.06 & \cellcolor{blue!20}\textbf{96.87} & 59.22 & \cellcolor{blue!20}\textbf{99.04} & \cellcolor{blue!8}69.77 & 32.20 \\
    RIFLEx & 28.98 & 88.03 & 97.84 & 96.70 & \cellcolor{blue!20}\textbf{59.42} & 98.95 & 69.68 & \cellcolor{blue!8}39.39 \\
    LoL & \cellcolor{blue!8}$5.50\pm1.19$ & \cellcolor{blue!8}$29.32\pm19.33$ & $97.79\pm0.10$ & $96.63\pm0.06$ & $59.01\pm0.17$ & $98.95\pm0.04$ & $69.34\pm0.25$ & $39.14\pm2.39$ \\
    \textbf{Ours} & \cellcolor{blue!20}\textbf{3.77} & \cellcolor{blue!20}\textbf{6.66} & \cellcolor{blue!20}\textbf{98.09} & \cellcolor{blue!8}96.85 & 59.03 & \cellcolor{blue!8}99.00 & \cellcolor{blue!20}\textbf{70.23} & 37.77 \\
    \hline
    \multicolumn{9}{c}{\textbf{100 seconds}} \\
    \hline
    Vanilla & 31.56 & 108.52 & 97.83 & 96.68 & \cellcolor{blue!8}59.29 & 98.94 & 69.65 & \cellcolor{blue!20}\textbf{39.39} \\
    NTK & 16.64 & 58.74 & \cellcolor{blue!8}98.03 & \cellcolor{blue!20}\textbf{96.84} & 59.04 & \cellcolor{blue!20}\textbf{99.04} & \cellcolor{blue!8}69.80 & 31.84 \\
    RIFLEx & 31.08 & 88.03 & 97.82 & 96.69 & \cellcolor{blue!20}\textbf{59.35} & 98.96 & 69.68 & \cellcolor{blue!8}38.33 \\
    LoL & \cellcolor{blue!8}$6.81\pm2.18$ & \cellcolor{blue!8}$42.09\pm15.30$ & $97.75\pm0.09$ & $96.60\pm0.05$ & $58.88\pm0.13$ & $98.95\pm0.04$ & $69.27\pm0.27$ & $38.31\pm1.92$ \\
    \textbf{Ours} & \cellcolor{blue!20}\textbf{4.00} & \cellcolor{blue!20}\textbf{6.78} & \cellcolor{blue!20}\textbf{98.05} & \cellcolor{blue!8}96.82 & 58.95 & \cellcolor{blue!8}98.99 & \cellcolor{blue!20}\textbf{70.24} & 38.05 \\
    \hline
    \multicolumn{9}{c}{\cellcolor{gray!10}\textbf{\textit{Results on Causal Forcing}}} \\
    \hline
    \multicolumn{9}{c}{\textbf{75 seconds}} \\
    \hline
    Vanilla & 33.39 & 90.73 & 95.32 & 95.27 & \cellcolor{blue!8}56.26 & 97.22 & 68.56 & \cellcolor{blue!20}\textbf{82.18} \\
    NTK & 25.52 & \cellcolor{blue!20}\textbf{59.37} & \cellcolor{blue!8}95.55 & \cellcolor{blue!8}95.34 & 56.01 & \cellcolor{blue!8}97.29 & 68.16 & 77.12 \\
    RIFLEx & 34.43 & 66.22 & 95.28 & 95.26 & 56.22 & 97.17 & \cellcolor{blue!8}68.66 & \cellcolor{blue!8}81.99 \\
    LoL & \cellcolor{blue!8}$15.82\pm2.31$ & $91.17\pm40.79$ & $95.09\pm0.17$ & $95.21\pm0.07$ & $54.51\pm0.43$ & $97.05\pm0.03$ & $67.43\pm0.25$ & $79.02\pm1.13$ \\
    \textbf{Ours} & \cellcolor{blue!20}\textbf{14.38} & \cellcolor{blue!8}66.14 & \cellcolor{blue!20}\textbf{96.53} & \cellcolor{blue!20}\textbf{95.85} & \cellcolor{blue!20}\textbf{57.75} & \cellcolor{blue!20}\textbf{97.72} & \cellcolor{blue!20}\textbf{70.09} & 71.22 \\
    \hline
    \multicolumn{9}{c}{\textbf{100 seconds}} \\
    \hline
    Vanilla & 37.54 & 90.73 & 95.22 & 95.23 & \cellcolor{blue!8}55.94 & 97.20 & 68.46 & \cellcolor{blue!20}\textbf{81.69} \\
    NTK & 27.17 & \cellcolor{blue!8}72.14 & \cellcolor{blue!8}95.41 & \cellcolor{blue!8}95.29 & 55.42 & \cellcolor{blue!8}97.21 & 67.84 & 76.14 \\
    RIFLEx & 37.97 & 77.24 & 95.21 & 95.23 & 55.91 & 97.17 & \cellcolor{blue!8}68.58 & \cellcolor{blue!8}80.84 \\
    LoL & \cellcolor{blue!8}$17.02\pm2.46$ & $93.42\pm38.22$ & $95.00\pm0.09$ & $95.21\pm0.04$ & $53.86\pm0.44$ & $97.02\pm0.04$ & $67.29\pm0.38$ & $77.70\pm1.51$ \\
    \textbf{Ours} & \cellcolor{blue!20}\textbf{15.19} & \cellcolor{blue!20}\textbf{66.14} & \cellcolor{blue!20}\textbf{96.48} & \cellcolor{blue!20}\textbf{95.82} & \cellcolor{blue!20}\textbf{57.51} & \cellcolor{blue!20}\textbf{97.72} & \cellcolor{blue!20}\textbf{70.01} & 71.30 \\
    \hline
  \end{tabular}}
  \endgroup
\end{table*}
 
\noindent \textbf{High-frequency Phase Reshaping.}
Although applying offsets to all temporal components eliminates sink collapse, we observe that it may slightly reduce visual quality during generation. 
According to Eq.~\eqref{eq-logits}, the sink attention logit is the summarization of contributions from all sub-vectors rotated by different RoPE components.
Note that different RoPE components $i$ correspond to different $A_{h,i}$, which means the contribution of each RoPE component to the total sink frame attention may be different, \emph{i.e.,} different RoPE components may play unequal roles in sink collapse.

To examine their contributions, we compare $A_{h,i}$ across temporal components indexed by $i$. Under the approximation in Eq.~\eqref{eq: approx-a-phi}, $A_{h,i}$ scales each head's contribution to $F_i(D)$.
We find that a small set of the high-frequency components dominates sink collapse and accounts for a significant portion of $\sum_{i}A_{h,i}$. For example, on LongLive~\citep{longlive}, components 0–4 account for 49.65\% of this sum despite comprising only 5 of the 22 components (see Appendix). We therefore apply offsets only to the sink-key sub-vectors corresponding to the $r$ highest frequency components.

\noindent\textbf{Low-frequency repetition.}
Previous work~\citep{prope} shows that as low-frequency RoPE components are the most invariant to token relative distance, they are most useful to detect semantic information. 
Inspired by this finding, to strengthen the role of sink-frame mechanism in extracting consistent content information, we expect the rotations induced by the remaining $P-r$ RoPE components to be as invariant to relative distance $D$ as possible.
Thus, we choose to repeat the lowest frequency within the remaining RoPE components, as the lowest frequency component is the most invariant to the relative distance. Specifically, we repeat $\omega_{P-1}$ in the remaining components 
\begin{equation}
\widetilde{\omega}_i=
\begin{cases}
\omega_i, & i<r,\\
\omega_{P-1}, & i\geq r.
\end{cases}
\label{eq:frequency_replacement}
\end{equation}
We empirically find that with such lowest-frequency repetition, long-horizon consistency is improved (see ablation studies in Sec.~\ref{sec:ablation} for details).

\noindent\textbf{RePhase RoPE.}
We introduce \emph{RePhase RoPE}, a training-free method that combines two operations. For the first $r$ high-frequency temporal components, we apply temporal offsets to adjust the phases of sink-key sub-vectors to eliminate sink collapse. For the remaining low-frequency components, we repeat the lowest native temporal frequency to improve long-horizon consistency. The overview of RePhase RoPE is shown in Fig.~\ref{fig:overview}. 
\section{Experiment}
\label{sec:experiment}
\providecommand{\method}{RePhase RoPE}
\providecommand{\tbd}{TBD}
\subsection{Setup}
\label{sec:exp_setup}
\begin{figure*}
    \centering
    \includegraphics[width=0.95\linewidth]{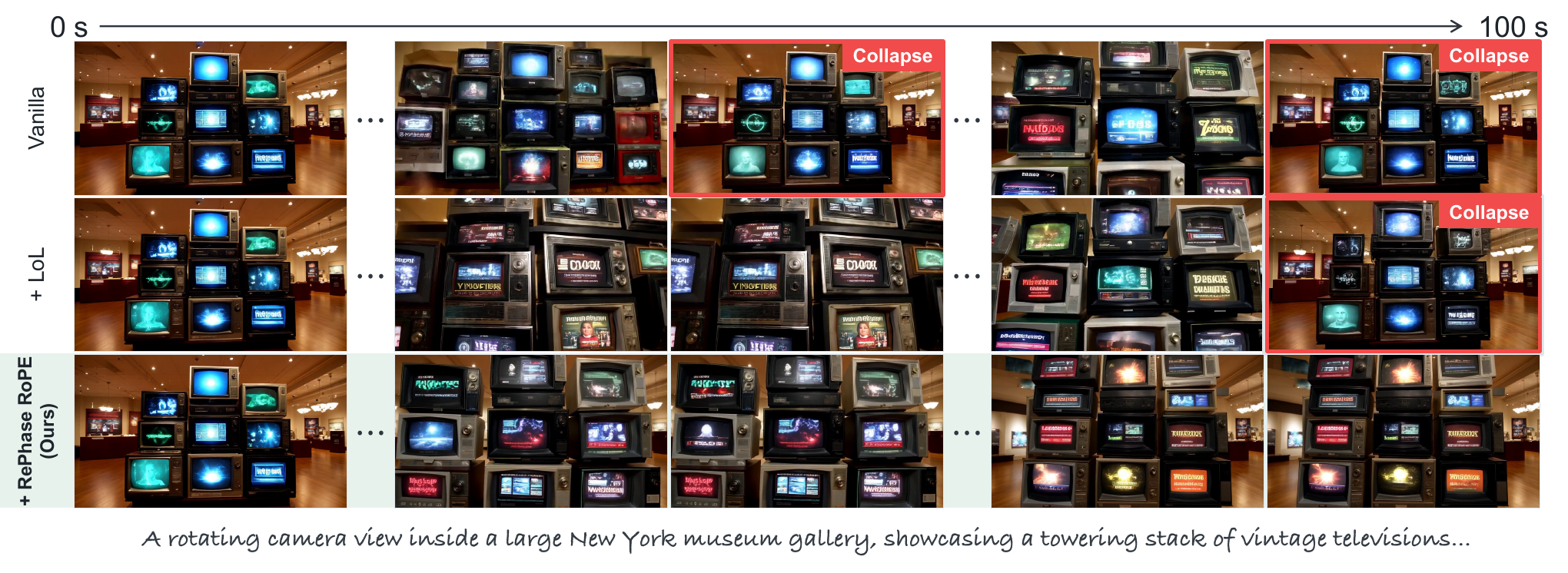}
    \vspace{-5mm} 
    \caption{\textbf{Qualitative comparisons with respect to sink collapse on LongLive.} The generated content abruptly reverts to the appearance of sink frames in the vanilla model and LoL, while \method{} avoids sink collapse effectively. Red boxes highlight sink collapse.
}
    \label{fig:qualitative_collapse}
    \vspace{-5mm}
\end{figure*}
\noindent \textbf{Backbones and evaluation settings.}
We evaluate two autoregressive video generation models with sink frames, LongLive~\citep{longlive} and Causal Forcing~\citep{CausalForcing}, on the 128 MovieGenBench~\citep{MovieGen} prompts, generating 75- and 100-second videos. For the sink-collapse mitigation comparison, all methods use a sliding window of 12 latent frames. The $r$ (Sec.~\ref{sec:replacement}) is set to 5 in our method.

\noindent \textbf{Baseline methods.}
To compare the effectiveness of different methods in mitigating sink collapse, we follow LoL~\citep{LoL} and evaluate our method against NTK-aware RoPE scaling~\citep{NTK-Aware}, RIFLEx~\citep{RIFLEx}, and LoL. We further compare generation consistency and visual quality with existing state-of-the-art methods designed to improve long-horizon video generation, including Deep Forcing~\citep{DeepForcing}, Infinity-RoPE~\citep{InfinityRoPE}, MemRoPE~\citep{MemRoPE} and FLEX~\citep{FLEX}. We reproduce all compared methods following the details described in original papers or publicly available code. 

\noindent\textbf{Evaluation metrics.}
For evaluating the effect of sink collapse, we use the same metric following previous work LoL, \emph{i.e.,} for frames $\{I_n\}_{n=0}^{N-1}$, 
\begin{equation}
d_n=\frac{\|I_n-I_0\|_2}{\|I_0\|_2},
\qquad
\mathrm{SC}(V)
=100\max_{0\leq n<N-1}(d_n-d_{n+1}).
\label{eq:sink_collapse_score}
\end{equation}
Larger $\mathrm{SC(V)}$ indicates more abrupt returns towards the initial frame. We report the mean and maximum per-video scores across different prompts as SC Avg and SC Max. 
For evaluating long-horizon consistency and generation quality, we use the six VBench-Long~\citep{vbench, huang2025vbench++} dimensions: subject consistency, background consistency, motion smoothness, dynamic degree, aesthetic quality and imaging quality.

\subsection{Comparison with Previous State-of-the-Arts}
\label{sec:main_results}
\begin{table}[!b]
\vspace{-3mm}
  \centering
  \caption{
    \textbf{Generation-quality comparison with existing state-of-the-art methods designed to improve long-horizon generation on Causal Forcing and LongLive.} All results use the same fixed 128 prompts and 100-second videos. Within each backbone, \colorbox{blue!20}{best} and \colorbox{blue!8}{second-best} shading denote the best and second-best results. S.C./B.C., M.S., A.Q./I.Q., and D.D. denote subject/background consistency, motion smoothness, aesthetic/imaging quality, and dynamic degree, respectively.
  }
  \label{tab:main_quality}
  \small
  \setlength{\tabcolsep}{5pt}
  \renewcommand{\arraystretch}{1.12}

  \resizebox{\linewidth}{!}{%
  \begin{tabular}{lcccccc}
    \toprule
    Method
      & S.C. $\uparrow$
      & B.C. $\uparrow$
      & M.S. $\uparrow$
      & A.Q. $\uparrow$
      & I.Q. $\uparrow$
      & D.D. $\uparrow$ \\
    \midrule

    \rowcolor{gray!10}
    \multicolumn{7}{l}{
      \textit{Results on LongLive}
    } \\
    Vanilla
      & 97.83 & 96.68 & 98.94 & \cellcolor{blue!20}\textbf{59.29} & 69.65 & 39.39 \\
    Deep Forcing
      & 97.57 & 96.46 & 98.86 & 58.19 & 68.93 & \cellcolor{blue!20}\textbf{52.09} \\
    Infinity-RoPE
      & 97.67 & 96.51 & 98.78 & 58.52 & \cellcolor{blue!20}\textbf{70.47} & 40.02 \\
    MemRoPE
      & 97.89 & 96.66 & 98.93 & 58.43 & \cellcolor{blue!8}70.31 & \cellcolor{blue!8}42.16 \\
    FLEX
      & \cellcolor{blue!8}97.92 & \cellcolor{blue!8}96.75 & \cellcolor{blue!20}\textbf{99.01} & \cellcolor{blue!8}59.13 & 69.69 & 34.47 \\
    \textbf{Ours}
      & \cellcolor{blue!20}\textbf{98.05} & \cellcolor{blue!20}\textbf{96.82} & \cellcolor{blue!8}98.99 & 58.95 & 70.24 & 38.05 \\
    \midrule

    \rowcolor{gray!10}
    \multicolumn{7}{l}{
      \textit{Results on Causal Forcing}
    } \\
    Vanilla
      & 95.22 & 95.23 & \cellcolor{blue!8}97.20 & 55.94 & 68.46 & 81.69 \\
    Deep Forcing
      & 95.33 & 95.19 & 97.18 & 55.60 & 69.43 & 87.03 \\
    Infinity-RoPE
      & \cellcolor{blue!8}95.34 & 95.13 & 96.43 & \cellcolor{blue!8}56.75 & 69.46 & \cellcolor{blue!8}87.20 \\
    MemRoPE
      & 94.97 & 95.06 & 96.81 & 55.38 & \cellcolor{blue!8}69.93 & \cellcolor{blue!20}\textbf{92.66} \\
    FLEX
      & 94.20 & \cellcolor{blue!20}\textbf{95.83} & 94.51 & 46.15 & 52.83 & 53.06 \\
    \textbf{Ours}
      & \cellcolor{blue!20}\textbf{96.48} & \cellcolor{blue!8}95.82 & \cellcolor{blue!20}\textbf{97.72} & \cellcolor{blue!20}\textbf{57.51} & \cellcolor{blue!20}\textbf{70.01} & 71.30 \\
    \bottomrule
  \end{tabular}%
  }
\end{table}

\begin{figure*}[t]
    \centering
    \includegraphics[width=0.95\linewidth]{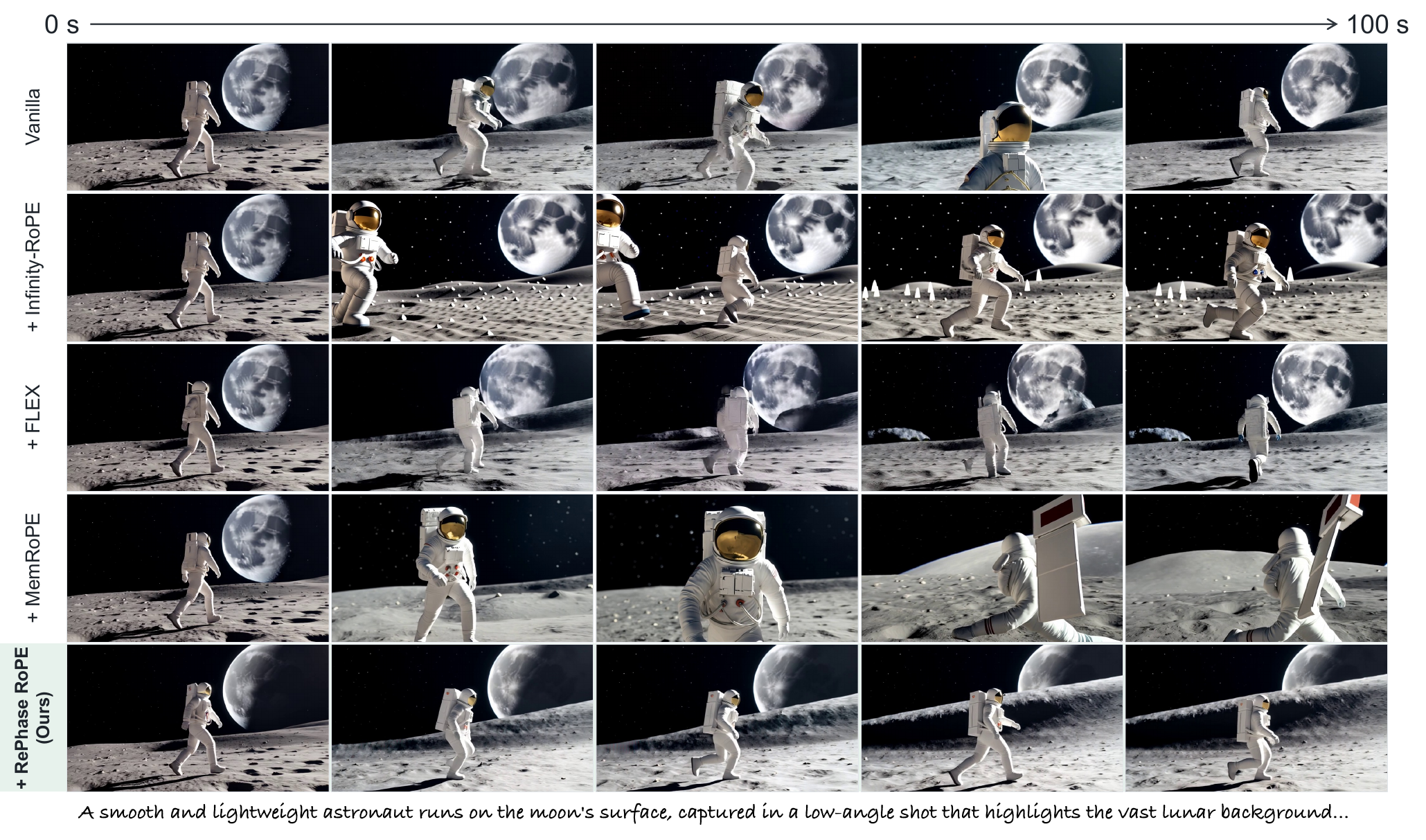}
    \vspace{-3mm} 
    \caption{
    \textbf{Qualitative comparison with existing state-of-the-art methods in long-horizon consistency and visual quality.}
    }
    \label{fig:qualitative_consistency}
    \vspace{-2mm}
\end{figure*}
\noindent \textbf{Sink collapse elimination.}
Table~\ref{tab:main_collapse} compares sink collapse and generation quality on two backbones. 
Generally speaking, our method performs favorably against previous works on both sink collapse mitigation and generation quality. For example, for 100s video generation with LongLive, previous state-of-the-art method LoL achieves 42.09 SC Max. In contrast, our method obtains much lower value with 6.78, showing superior sink collapse mitigation effect. 
Additionally, we find that for previous works, sink collapse becomes more severe as the generated videos grow longer. In contrast, our method effectively mitigates sink collapse regardless of the length of generated video. 
For example, on LongLive, when generation extends from 75 to 100 seconds, LoL's SC Max increases from 29.32 to 42.09, whereas our scores remain low at 6.66 and 6.78, respectively.

\noindent \textbf{Long-horizon generation quality.}
\begin{table*}[!t]
  \centering
  \caption{
  \textbf{Ablation of high-frequency phase reshaping and low-frequency repetition on LongLive over 100-second videos.}
  H.F. and L.F. denote the first $r=5$ high-frequency components and the remaining low-frequency components, respectively.
  Off. and Rep. denote temporal offsets and low-frequency repetition.
  Best results are shown in bold.
  }
  \vspace{-1mm}
  \label{tab:component_ablation}
  \small
  \setlength{\tabcolsep}{4pt}
  \renewcommand{\arraystretch}{1.0}

  \resizebox{\textwidth}{!}{%
  \begin{tabular}{lccc|c|cccccc}
    \hline
    
      & H.F. Off.
      & L.F. Off.
      & L.F. Rep.
      & SC Avg $\downarrow$
      & S.C. $\uparrow$
      & B.C. $\uparrow$
      & M.S. $\uparrow$
      & A.Q. $\uparrow$
      & I.Q. $\uparrow$
      & D.D. $\uparrow$ \\
    \hline

    Vanilla
      & $\times$ & $\times$ & $\times$
      & 31.56
      & 97.83 & 96.68 & 98.94
      & \textbf{59.29} & 69.65 & 39.39 \\

    All-component offsets
      & $\checkmark$ & $\checkmark$ & $\times$
      & \textbf{3.64}
      & 97.76 & 96.61 & 98.95
      & 58.59 & 69.08 & 35.94 \\

    High-frequency offsets
      & $\checkmark$ & $\times$ & $\times$
      & 4.02
      & 97.72 & 96.57 & 98.96
      & 58.69 & 69.15 & \textbf{40.64} \\

    \textbf{\method{}}
      & $\checkmark$ & $\times$ & $\checkmark$
      & 4.00
      & \textbf{98.05} & \textbf{96.82} & \textbf{98.99}
      & 58.95 & \textbf{70.24} & 38.05 \\
    \hline
  \end{tabular}%
  }
  \vspace{-2.5mm}
\end{table*}
Table~\ref{tab:main_quality} compares \method{} with existing state-of-the-art methods designed to improve long-horizon video generation. On LongLive, our method achieves the highest subject and background consistency, while maintaining motion smoothness and aesthetic quality comparable to the backbone. On Causal Forcing, our method improves most quality metrics, achieving the best subject consistency, motion smoothness, aesthetic quality and imaging quality. In particular, subject consistency increases from 95.22 to 96.48 and imaging quality from 68.46 to 70.01 compared with the backbone. 
These results demonstrate the effectiveness of \method{} in improving long-horizon consistency and visual quality across both backbones. 
Note that considering Dynamic Degree, LongLive is much lower than Causal Forcing and ours is also lower than vanilla Causal Forcing. It is because this metric only evaluates pixel movements without considering the motion rationality.
Thus, a purely lower value of this metric does not necessarily mean poor dynamic quality. 
This can be verified by the video demonstrations in our supplementary materials.

\subsection{Ablation Studies}
\label{sec:ablation}
\noindent \textbf{Effect of high-frequency phase reshaping.}
As shown in Table~\ref{tab:component_ablation}, with LongLive as the baseline, applying temporal offsets to all components reduces SC Avg from 31.56 to 3.64. Restricting offsets to the first $r=5$ high-frequency components achieves a similarly low score of 4.02, maintaining effective sink collapse suppression. We further conduct an offset intervention experiment (see Appendix), which shows that operating the first $r=5$ high-frequency components aligns well with the occurrence of sink collapse. These results verify that phase reshaping in high-frequency RoPE components suppresses sink collapse.

\noindent \textbf{Effect of low-frequency repetition.}
With offsets applied only to the first $r=5$ high-frequency components, we further compare generation with and without low-frequency repetition in Table~\ref{tab:component_ablation}. Low-frequency repetition increases subject consistency from 97.72 to 98.05 and imaging quality from 69.15 to 70.24, while SC Avg remains nearly unchanged (4.02 vs. 4.00). These gains show that low-frequency repetition improves generation consistency and quality without disturbing sink-collapse suppression.

\noindent \textbf{Qualitative results.}
Fig.~\ref{fig:qualitative_collapse} provides qualitative comparisons around sink collapse events. Fig.~\ref{fig:qualitative_consistency} further shows the advantages of \method{} over existing state-of-the-art methods in generation consistency and visual quality. More qualitative results are provided in Appendix.

\section{Conclusion}
\label{sec:conclusion}
In this work, we propose RePhase RoPE, a principled way to mitigate sink collapse and improve long-horizon consistency in autoregressive video generation.
Specifically, we formulate sink collapse mitigation as a minimax optimization. Based on our two findings, we simplify the optimization objective and derive the temporal offsets to adjust the phase of temporal RoPE to reach the optimal value of the minimax objective. Further, we find that sink collapse is largely determined by high-frequency RoPE components and choose only to apply temporal offsets to these high-frequency RoPE components. 
Moreover, we repeat the lowest frequency in the remaining RoPE components for improving generation consistency.
Our method is training-free and easy to implement. 
Experiments verify the effectiveness of our method.
We hope our method may inspire more effective RoPE design for autoregressive video generation. 

\newpage
\clearpage
\setcounter{page}{1}
\maketitlesupplementary

\appendix
\setcounter{section}{0}
\setcounter{figure}{0}
\setcounter{table}{0}
\renewcommand{\thesection}{A\arabic{section}}
\renewcommand{\thesubsection}{\thesection.\arabic{subsection}}
\renewcommand{\theHfigure}{appendix.\arabic{figure}}
\renewcommand{\theHtable}{appendix.\arabic{table}}

\section{Construction and Proof of Optimal Temporal Offsets}
\label{app: proof}

We fix a temporal RoPE component and omit the component index, following Sec.~\ref{sec:offsets}. Under the approximations in that section, we use fixed $A_h\geq 0$ and a shared angle $\phi$.
Recall that $W=\sum_{h=1}^{H}A_h$, $A_{\max}=\max_h A_h$, and $C(\boldsymbol{\Delta})=\sum_{h=1}^{H}A_h e^{-\mathrm{j}\omega\Delta_h}$.
We show that the proposed construction attains
\begin{equation}
J^\star
=
\min_{\boldsymbol{\Delta}}
|C(\boldsymbol{\Delta})|
=
\max\{2A_{\max}-W,\,0\}.
\end{equation}

\paragraph{Reduction of the minimax objective.}
Under the approximations,
$F(D;\boldsymbol{\Delta})
=\operatorname{Re}[e^{\mathrm{j}(D\omega+\phi)}
C(\boldsymbol{\Delta})]$.
For fixed offsets, $D\omega+\phi$ varies over a complete
cycle as $D$ ranges over $(0,T]$, where $T=2\pi/\omega$.
Therefore,
\begin{equation}
\max_{D\in(0,T]}
F(D;\boldsymbol{\Delta})
=
|C(\boldsymbol{\Delta})|,
\end{equation}
and the minimax objective reduces to minimizing
$|C(\boldsymbol{\Delta})|$.

\paragraph{Lower bound.}
Choose a head $h^\star$ with $A_{h^\star}=A_{\max}$. Applying the triangle inequality gives
\begin{equation}
\begin{aligned}
|C(\boldsymbol{\Delta})|
&=\left|
A_{\max}e^{-\mathrm{j}\omega\Delta_{h^\star}}
+\sum_{h\neq h^\star}
A_h e^{-\mathrm{j}\omega\Delta_h}
\right|\\
&\geq A_{\max}
-\left|
\sum_{h\neq h^\star}
A_h e^{-\mathrm{j}\omega\Delta_h}
\right|\\
&\geq A_{\max}
-\sum_{h\neq h^\star}A_h\\
&=2A_{\max}-W.
\end{aligned}
\end{equation}
The first inequality follows from the reverse triangle inequality, and the second from the triangle inequality, using $|e^{-\mathrm{j}\omega\Delta_h}|=1$.
Together with $|C(\boldsymbol{\Delta})|\geq 0$, this yields
\begin{equation}
|C(\boldsymbol{\Delta})|
\geq \max\{2A_{\max}-W,\,0\}.
\label{eq:app_lower_bound}
\end{equation}
We next construct head-wise temporal offsets that attain
this bound.

\paragraph{Constructing optimal temporal offsets.}
To construct the offsets, we divide the attention heads into three groups $\mathcal{G}_g$ ($g=1,2,3$) according to $A_h$ and assign the same temporal offset to heads within each group. We define the corresponding group phase as $\gamma_g=-\omega\Delta_h$ for $h\in\mathcal{G}_g$. For each group, we define
\begin{equation}
B_g=\sum_{h\in\mathcal{G}_g}A_h,
\qquad g\in\{1,2,3\}.
\end{equation}
We choose the groups and their phases $\gamma_g$ as follows to reach the theoretical minimum derived above. If $W=0$, all $A_h$ are zero, and setting $\Delta_h^\star=0$ for every head gives $C(\boldsymbol{\Delta}^\star)=0$. We therefore consider $W>0$ below.

\paragraph{Three-group construction.}
When $2A_{\max}\leq W$, we construct $\mathcal{G}_1$ and $\mathcal{G}_2$ sequentially in the same way. For each $g\in\{1,2\}$, we rank the currently unassigned heads according to $A_h$ in ascending order:
\begin{equation}
A_{(0)}\leq A_{(1)}\leq\cdots\leq A_{(h^m)},
\end{equation}
where $(j)$ denotes the head index at position $j$ in this ordering.

We start with $\mathcal{G}_g=\{(h^m)\}$. If additional heads can be added without exceeding $W/2$, we set
\begin{equation}
\mathcal{G}_g
=
\{(h^m)\}\cup\{(0),(1),\ldots,(\tilde h)\},
\end{equation}
where $\tilde h$ is the largest index satisfying $0\leq\tilde h<h^m$ and
\begin{equation}
A_{(h^m)}
+\sum_{h'=0}^{\tilde h}A_{(h')}
\leq \frac{W}{2}.
\end{equation}
Otherwise, the group contains only the head $(h^m)$.

After each group is formed, its heads are removed from the unassigned heads. The bound $W/2$ remains unchanged for both groups. The remaining heads form $\mathcal{G}_3$. When selecting among heads with the same $A_h$, we choose the one with the smallest index.

By construction, $0<B_1\leq W/2$. The remaining heads have a total sum
$W-B_1\geq W/2>0$, so the second group can be initialized. To show that $B_3\leq W/2$, let
\begin{equation}
\rho=\frac{W}{2}-B_1.
\end{equation}
After the first group is formed, every remaining head has $A_h>\rho$. Otherwise, the smallest remaining value could still be added without exceeding $W/2$. The head used to initialize the second group therefore has $A_h>\rho$, giving $\rho<B_2\leq W/2$. Hence,
\begin{equation}
\begin{aligned}
B_3
&=W-B_1-B_2\\
&=\frac{W}{2}+\rho-B_2\\
&<\frac{W}{2}.
\end{aligned}
\end{equation}
Thus, all three group sums are nonnegative and at most
$W/2$.
Since $B_1+B_2+B_3=W$, they satisfy the triangle inequalities
\begin{equation}
B_g\leq\sum_{g'\neq g}B_{g'},
\qquad g\in\{1,2,3\}.
\label{eq:app_group_triangle_inequalities}
\end{equation}

\paragraph{Group phases.}
The group vectors can therefore form a closed triangle. We choose the group phases as
\begin{equation}
\begin{aligned}
\gamma_1=0,\quad
\gamma_2&=
\arccos\!\left(
\frac{B_3^2-B_1^2-B_2^2}{2B_1B_2}
\right),\\
\gamma_3&=
\begin{cases}
\arg\!\left[-(B_1+B_2e^{\mathrm{j}\gamma_2})\right],
& B_3>0,\\
0, & B_3=0.
\end{cases}
\end{aligned}
\label{eq:app_group_phases}
\end{equation}
The triangle inequalities ensure that the input to
$\arccos$ lies in $[-1,1]$.
Moreover,
\begin{equation}
\begin{aligned}
\left|B_1+B_2e^{\mathrm{j}\gamma_2}\right|^2
&=B_1^2+B_2^2+2B_1B_2\cos\gamma_2\\
&=B_3^2.
\end{aligned}
\end{equation}
If $B_3>0$, then $B_3e^{\mathrm{j}\gamma_3} =-(B_1+B_2e^{\mathrm{j}\gamma_2})$. If $B_3=0$, then $B_1+B_2e^{\mathrm{j}\gamma_2}=0$, and the choice of $\gamma_3$ does not affect the sum. Consequently,
\begin{equation}
\sum_{g=1}^{3}B_g e^{\mathrm{j}\gamma_g}=0.
\label{eq:app_phase_cancellation}
\end{equation}
This construction attains the theoretical minimum of zero.

\paragraph{Case with $2A_{\max}>W$.}
When $2A_{\max}>W$, the head $h^\star$ forms a separate group whose vector is placed opposite the other two. We set
$\mathcal{G}_1=\{h^\star\}$,
$\mathcal{G}_2=\{1,\ldots,H\}\setminus\{h^\star\}$,
and $\mathcal{G}_3=\varnothing$, and assign
\begin{equation}
\gamma_1=0,\qquad \gamma_2=\gamma_3=\pi.
\end{equation}
Consequently,
\begin{equation}
\begin{aligned}
\sum_{g=1}^{3}B_g e^{\mathrm{j}\gamma_g}
&=A_{\max}-(W-A_{\max})\\
&=2A_{\max}-W.
\end{aligned}
\end{equation}
This construction attains the lower bound.

\paragraph{Conversion to temporal offsets.}
For each head $h\in\mathcal{G}_g$, we set
\begin{equation}
\Delta_h^\star=-\frac{\gamma_g}{\omega},
\qquad
e^{-\mathrm{j}\omega\Delta_h^\star}
=e^{\mathrm{j}\gamma_g}.
\label{eq:app_phase_offset_relation}
\end{equation}
The negative sign arises because the sink-Key phase is subtracted from the Query phase. Therefore,
\begin{equation}
\begin{aligned}
C(\boldsymbol{\Delta}^\star)
&=\sum_{g=1}^{3}
  \sum_{h\in\mathcal{G}_g}
  A_h e^{\mathrm{j}\gamma_g}\\
&=\sum_{g=1}^{3}B_g e^{\mathrm{j}\gamma_g}.
\end{aligned}
\end{equation}
Combining all cases gives
\begin{equation}
\begin{aligned}
|C(\boldsymbol{\Delta}^\star)|
&=\min_{\boldsymbol{\Delta}}
|C(\boldsymbol{\Delta})|\\
&=\max\{2A_{\max}-W,\,0\}.
\end{aligned}
\label{eq:app_attained_optimum}
\end{equation}
These offsets attain the theoretical optimum of the minimax objective under our approximations.

\begin{figure*}[!t]
    \centering
    \includegraphics[width=\linewidth]{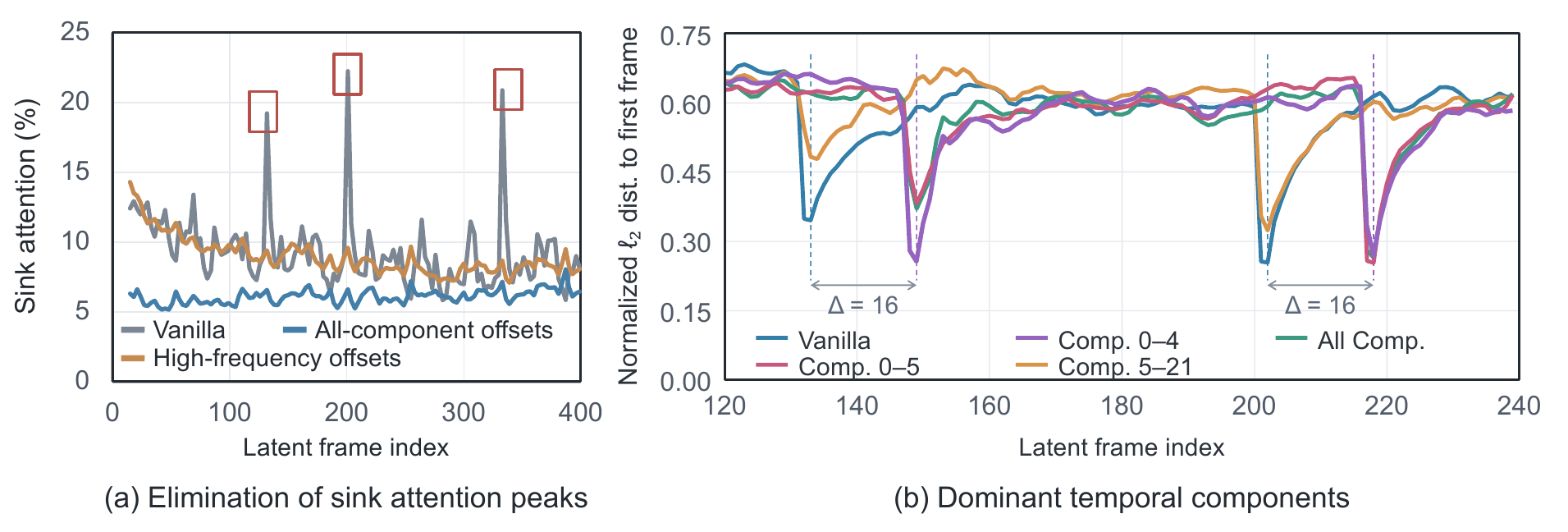}
    \caption{\textbf{Effect of temporal offsets and selection of dominant temporal components (Best viewed in color).} (a) Red boxes highlight abrupt peaks in sink attention in the vanilla model. Applying temporal offsets to either all temporal components or only the first $r=5$ high-frequency components eliminates these peaks. (b) We apply a common temporal offset $\Delta=16$ across heads to the sink-Key sub-vectors of different component subsets. Offsets on components~0-4 reproduce the delay of approximately 16 latent frames observed with offsets on all components, whereas offsets on components~5-21 have little effect on when sink collapse occurs. Extending components~0-4 to components~0-5 produces no obvious change, supporting our choice of the five highest-frequency components ($r=5$). Comp. denotes temporal RoPE components.}
    \label{fig:dominant}
\end{figure*}
\section{Effect of Temporal Offsets on Sink Attention}
\label{app:sink_mass}

We examine the effect of temporal offsets constructed from our minimax objective on sink attention during generation. As shown in Fig.~\ref{fig:dominant}(a), red boxes highlight abrupt peaks in sink attention in the vanilla model of LongLive (gray), which indicates the occurrence of sink collapse. Applying these offsets to either all temporal components (blue) or only the first $r=5$ high-frequency components (orange) eliminates these peaks. These results show that 
applying head-wise temporal offsets to high-frequency RoPE components of sink frames can effectively suppress peaks in sink attention and thus mitigate sink collapse.

\section{Selection of High-Frequency Components}
\label{app:component_selection}

We apply a common temporal offset $\Delta=16$ across all heads by additionally rotating the sink-Key sub-vectors of each selected component $i$ by $\omega_i\Delta$. This changes their temporal RoPE phase from $D\omega_i$ to $(D-\Delta)\omega_i$. Applying the offset to all temporal components is expected to delay collapse by approximately $\Delta=16$ latent frames. We then examine which subsets of components reproduce this shift to identify the components that dominate sink collapse.

Fig.~\ref{fig:dominant}(b) shows the normalized distance between generated frames and the first frame during generation. A sudden drop means that the generated frame becomes much more similar to the first frame, indicating sink collapse. As expected, applying offsets to all components (green) shifts these drops approximately 16 latent frames later than in the vanilla model of LongLive (blue), as indicated by the arrows. Applying offsets only to components~0-4 (purple) produces similar shifts, whereas offsets on components~5-21 (orange) have little effect on when sink collapse occurs. Extending components~0-4 to components~0-5 (pink) produces no obvious change. These results show that the first five high-frequency components dominate sink collapse, supporting our choice of $r=5$.

\section{Distribution of $A_{h,i}$}
\label{sec:amplitude}
\begin{figure}[!t]
    \centering
    \includegraphics[width=\linewidth]{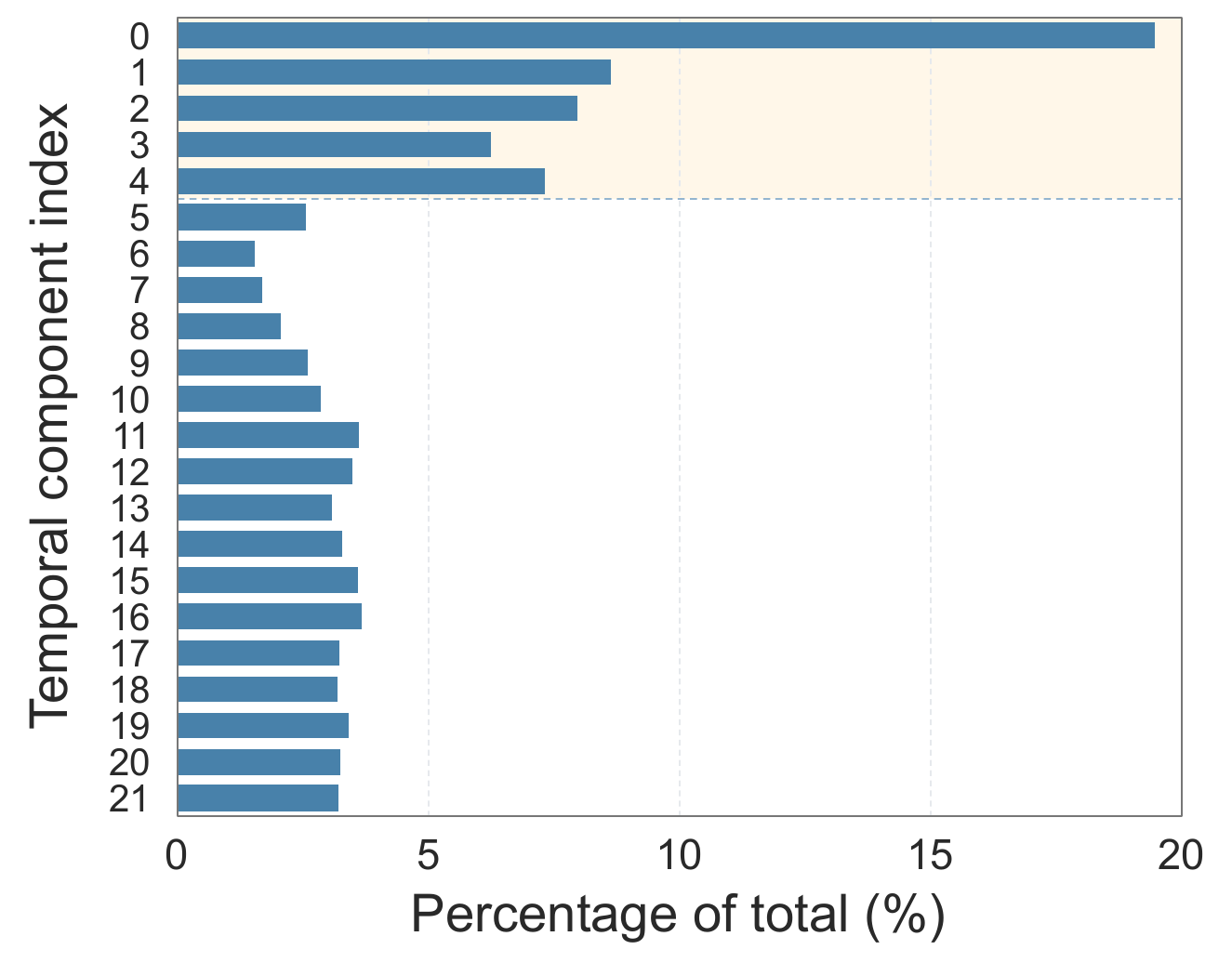}
    \caption{\textbf{Distribution of $A_{h,i}$ across temporal
    RoPE components.} Each bar shows a component's percentage
    of the total. The shaded region highlights the first
    $r=5$ high-frequency components, which account for
    49.65\% of the total despite comprising only 5 of
    the 22 temporal components.}
    \label{fig:amplitude_distribution}
\end{figure}
\begin{figure*}[!t]
    \centering
    \includegraphics[width=0.95\linewidth]{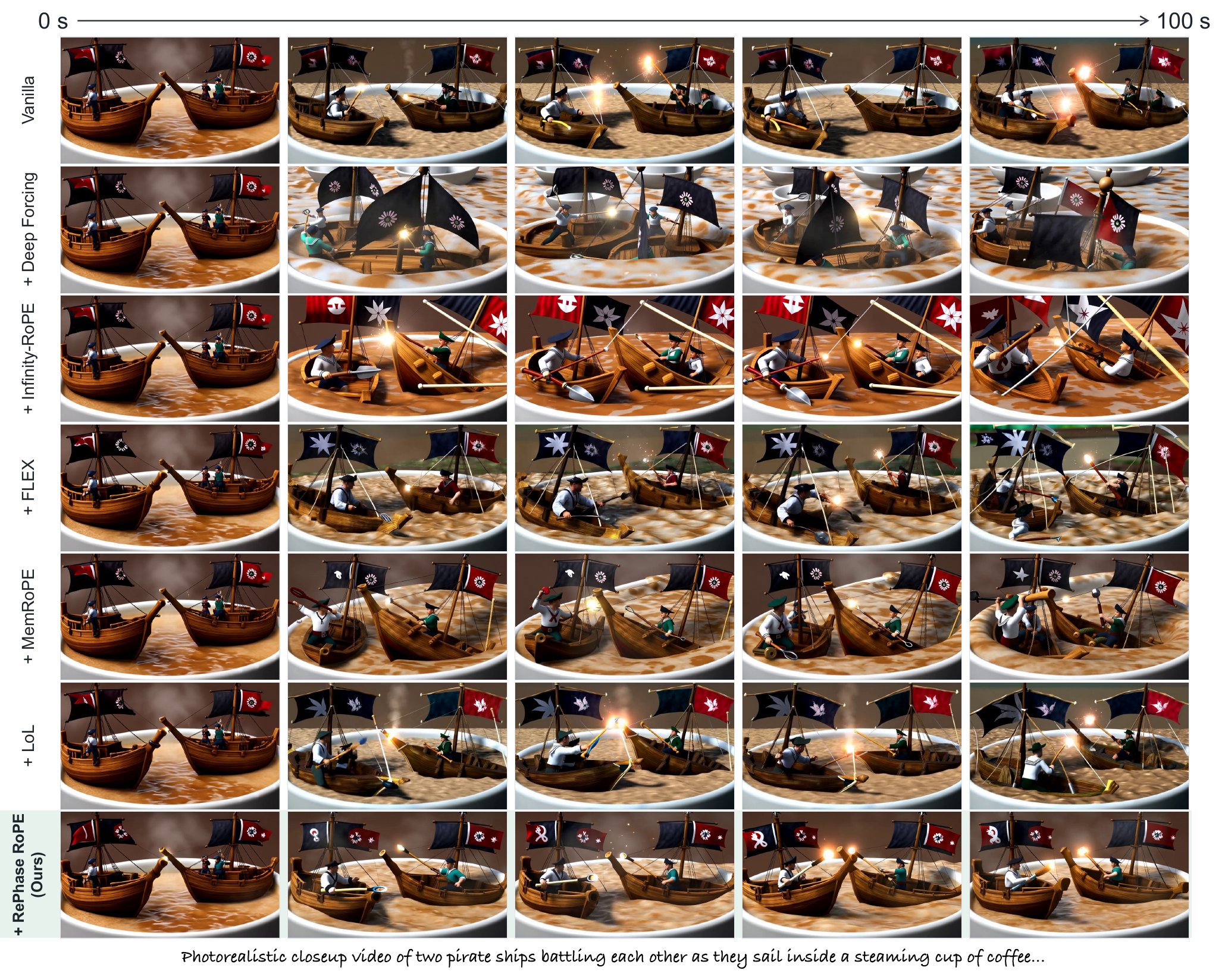}
    \caption{\textbf{Additional qualitative comparisons on LongLive.} We compare RePhase RoPE with the vanilla model and existing methods designed to improve long-horizon video generation.}
    \label{fig:app_longlive_quality}
\end{figure*}
For the comparison in Sec.~\ref{sec:replacement}, we first compute the product of the mean Query and sink-Key sub-vector norms for each head and component. We average these values over time and equally across heads, layers and denoising calls, then normalize each component's mean by the sum over all temporal components. Fig.~\ref{fig:amplitude_distribution} shows this distribution.

\section{More Qualitative Results}
We provide additional qualitative comparisons on Causal Forcing and LongLive to show long-horizon consistency and visual quality. The corresponding videos are included in the supplementary archive.

\subsection{LongLive}
\paragraph{Comparison with existing methods.}
Fig.~\ref{fig:app_longlive_quality} provides additional comparisons with existing methods on LongLive, showing the advantages of RePhase RoPE in long-horizon consistency and visual quality.

\paragraph{Ultra long-horizon generation.}
\begin{figure*}
    \centering
    \includegraphics[width=0.8\linewidth]{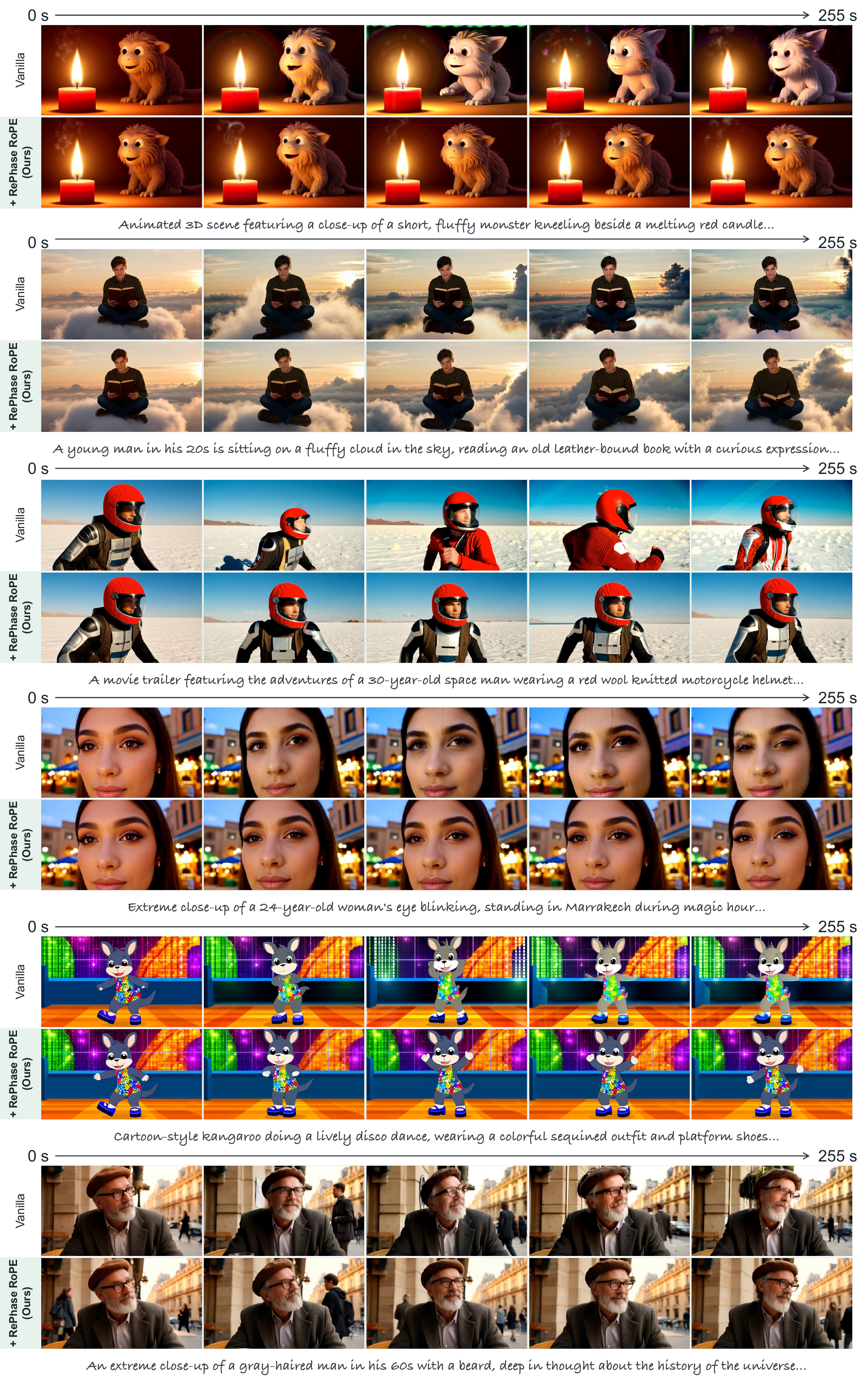}
    \vspace{-4mm}
    \caption{\textbf{Qualitative comparisons of ultra long-horizon generation on LongLive.} We compare the vanilla model with RePhase RoPE over 255 seconds. Five frames are sampled across the generation horizon to show long-horizon consistency and visual quality.
}
    \label{fig:ultra}
\end{figure*}
Fig.~\ref{fig:ultra} extends the qualitative comparison to 255-second videos, showing that RePhase RoPE improves long-horizon consistency and visual quality over the vanilla model.

\subsection{Causal Forcing}
\begin{figure*}[t]
    \centering
    \includegraphics[width=0.95\linewidth]{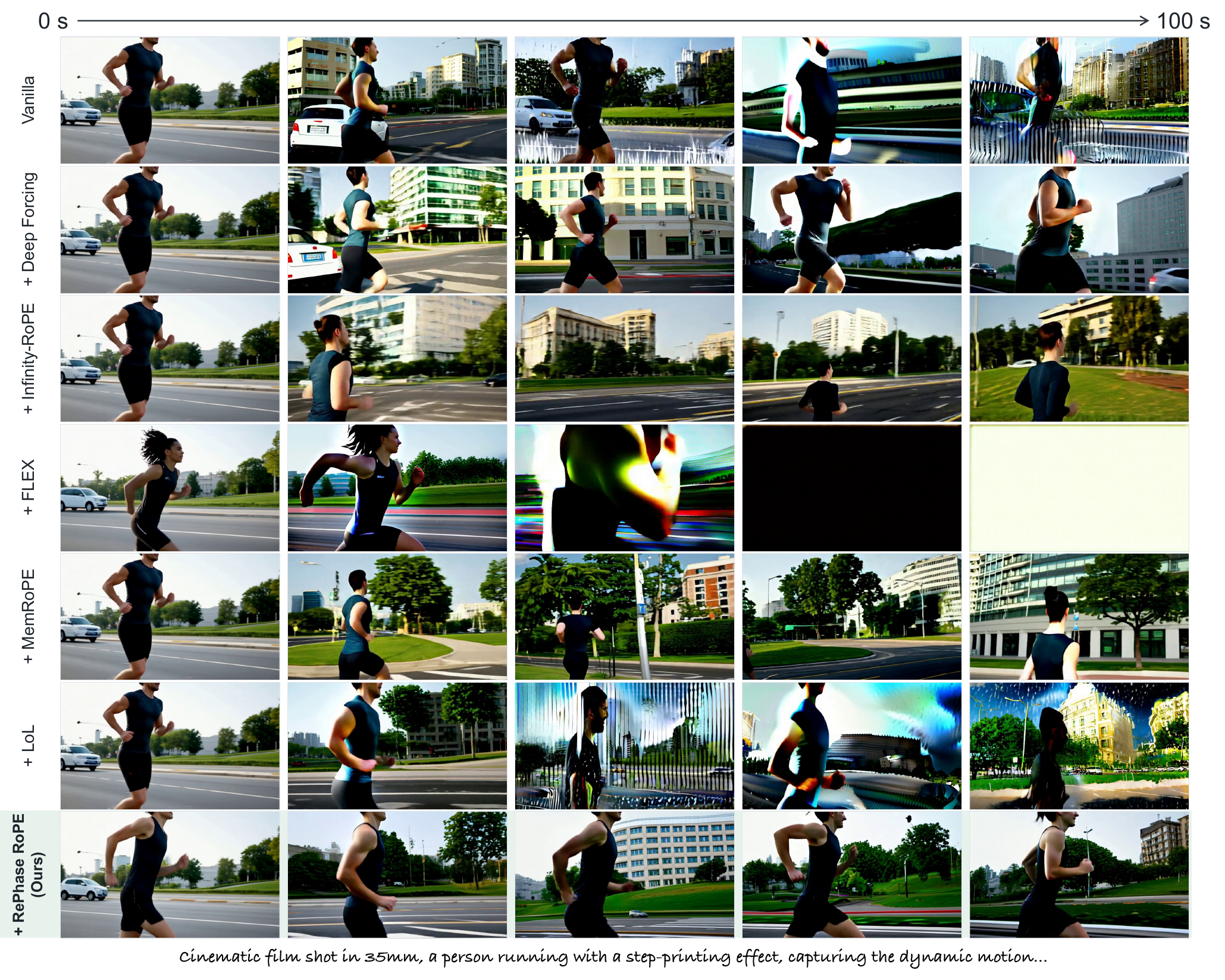}
    \caption{\textbf{Additional qualitative comparisons
    on Causal Forcing.} We compare RePhase RoPE with the vanilla model and existing methods designed to improve long-horizon video generation.
}
    \label{fig:app_causal_quality}
\end{figure*}
Fig.~\ref{fig:app_causal_quality} provides additional comparisons with existing methods on Causal Forcing, showing the advantages of RePhase RoPE in long-horizon consistency and visual quality. The corresponding videos also show motion quality and temporal continuity, as discussed in Sec.~\ref{sec:main_results}.


{
    \small
    \begin{thebibliography}{51}
\providecommand{\natexlab}[1]{#1}
\providecommand{\url}[1]{\texttt{#1}}
\expandafter\ifx\csname urlstyle\endcsname\relax
  \providecommand{\doi}[1]{doi: #1}\else
  \providecommand{\doi}{doi: \begingroup \urlstyle{rm}\Url}\fi

\bibitem[Barbero et~al.(2024)Barbero, Vitvitskyi, Perivolaropoulos, Pascanu,
  and Veli{\v{c}}kovi{\'c}]{prope}
Federico Barbero, Alex Vitvitskyi, Christos Perivolaropoulos, Razvan Pascanu,
  and Petar Veli{\v{c}}kovi{\'c}.
\newblock Round and round we go! what makes rotary positional encodings useful?
\newblock \emph{arXiv preprint arXiv:2410.06205}, 2024.

\bibitem[Blattmann et~al.(2023)Blattmann, Dockhorn, Kulal, Mendelevitch,
  Kilian, Lorenz, Levi, English, Voleti, Letts, et~al.]{StableVideoDiffusion}
Andreas Blattmann, Tim Dockhorn, Sumith Kulal, Daniel Mendelevitch, Maciej
  Kilian, Dominik Lorenz, Yam Levi, Zion English, Vikram Voleti, Adam Letts,
  et~al.
\newblock Stable video diffusion: Scaling latent video diffusion models to
  large datasets.
\newblock \emph{arXiv preprint arXiv:2311.15127}, 2023.

\bibitem[bloc97(2023)]{NTK-Aware}
bloc97.
\newblock {NTK-Aware Scaled RoPE allows LLaMA models to have extended (8k+)
  context size without any fine-tuning and minimal perplexity degradation.},
  2023.

\bibitem[Brooks et~al.(2024)Brooks, Peebles, Holmes, DePue, Guo, Jing, Schnurr,
  Taylor, Luhman, Luhman, Ng, Wang, and Ramesh]{Sora}
Tim Brooks, Bill Peebles, Connor Holmes, Will DePue, Yufei Guo, Li Jing, David
  Schnurr, Joe Taylor, Troy Luhman, Eric Luhman, Clarence Ng, Ricky Wang, and
  Aditya Ramesh.
\newblock Video generation models as world simulators.
\newblock 2024.

\bibitem[Chen et~al.(2024)Chen, Mart{\'\i}~Mons{\'o}, Du, Simchowitz, Tedrake,
  and Sitzmann]{DiffusionForcing}
Boyuan Chen, Diego Mart{\'\i}~Mons{\'o}, Yilun Du, Max Simchowitz, Russ
  Tedrake, and Vincent Sitzmann.
\newblock Diffusion forcing: Next-token prediction meets full-sequence
  diffusion.
\newblock \emph{Advances in Neural Information Processing Systems},
  37:\penalty0 24081--24125, 2024.

\bibitem[Chen et~al.(2023)Chen, Wong, Chen, and Tian]{PI}
Shouyuan Chen, Sherman Wong, Liangjian Chen, and Yuandong Tian.
\newblock Extending context window of large language models via positional
  interpolation.
\newblock \emph{arXiv preprint arXiv:2306.15595}, 2023.

\bibitem[Cui et~al.(2026{\natexlab{a}})Cui, Wu, Li, Yang, Li, Wang, Bai, Ban,
  and Hsieh]{LoL}
Justin Cui, Jie Wu, Ming Li, Tao Yang, Xiaojie Li, Rui Wang, Andrew Bai,
  Yuanhao Ban, and Cho-Jui Hsieh.
\newblock Lol: Longer than longer, scaling video generation to hour.
\newblock \emph{arXiv preprint arXiv:2601.16914}, 2026{\natexlab{a}}.

\bibitem[Cui et~al.(2026{\natexlab{b}})Cui, Wu, Li, Yang, Li, Wang, Bai, Ban,
  and Hsieh]{SelfForcing++}
Jiaxing Cui, Jie Wu, Ming Li, Tao Yang, Xiaojie Li, Rui Wang, Andrew Bai,
  Yuanhao Ban, and Cho-Jui Hsieh.
\newblock Self-forcing++: Towards minute-scale high-quality video generation.
\newblock In \emph{International Conference on Learning Representations}, pages
  85802--85822, 2026{\natexlab{b}}.

\bibitem[Devlin et~al.(2019)Devlin, Chang, Lee, and Toutanova]{Bert}
Jacob Devlin, Ming-Wei Chang, Kenton Lee, and Kristina Toutanova.
\newblock Bert: Pre-training of deep bidirectional transformers for language
  understanding.
\newblock In \emph{Proceedings of the 2019 conference of the North American
  chapter of the association for computational linguistics: human language
  technologies, volume 1 (long and short papers)}, pages 4171--4186, 2019.

\bibitem[Ding et~al.(2024)Ding, Zhang, Zhang, Xu, Shang, Xu, Yang, and
  Yang]{LongRoPE}
Yiran Ding, Li~Lyna Zhang, Chengruidong Zhang, Yuanyuan Xu, Ning Shang, Jiahang
  Xu, Fan Yang, and Mao Yang.
\newblock Longrope: Extending llm context window beyond 2 million tokens.
\newblock \emph{arXiv preprint arXiv:2402.13753}, 2024.

\bibitem[Dosovitskiy et~al.(2020)Dosovitskiy, Beyer, Kolesnikov, Weissenborn,
  Zhai, Unterthiner, Dehghani, Minderer, Heigold, Gelly, et~al.]{ViT}
Alexey Dosovitskiy, Lucas Beyer, Alexander Kolesnikov, Dirk Weissenborn,
  Xiaohua Zhai, Thomas Unterthiner, Mostafa Dehghani, Matthias Minderer, Georg
  Heigold, Sylvain Gelly, et~al.
\newblock An image is worth 16x16 words: Transformers for image recognition at
  scale.
\newblock \emph{arXiv preprint arXiv:2010.11929}, 2020.

\bibitem[Feng et~al.(2026)Feng, Cui, Ban, and Hsieh]{OneForcing}
Jiaqi Feng, Justin Cui, Yuanhao Ban, and Cho-Jui Hsieh.
\newblock One-forcing: Towards stable one-step autoregressive video generation.
\newblock \emph{arXiv preprint arXiv:2605.23458}, 2026.

\bibitem[Ho et~al.(2022)Ho, Salimans, Gritsenko, Chan, Norouzi, and
  Fleet]{VideoDiffudionModels}
Jonathan Ho, Tim Salimans, Alexey Gritsenko, William Chan, Mohammad Norouzi,
  and David~J Fleet.
\newblock Video diffusion models.
\newblock \emph{Advances in neural information processing systems},
  35:\penalty0 8633--8646, 2022.

\bibitem[Huang et~al.(2026)Huang, Li, He, Zhou, and Shechtman]{SelfForcing}
Xun Huang, Zhengqi Li, Guande He, Mingyuan Zhou, and Eli Shechtman.
\newblock Self forcing: Bridging the train-test gap in autoregressive video
  diffusion.
\newblock \emph{Advances in Neural Information Processing Systems},
  38:\penalty0 167283--167308, 2026.

\bibitem[Huang et~al.(2024)Huang, He, Yu, Zhang, Si, Jiang, Zhang, Wu, Jin,
  Chanpaisit, Wang, Chen, Wang, Lin, Qiao, and Liu]{vbench}
Ziqi Huang, Yinan He, Jiashuo Yu, Fan Zhang, Chenyang Si, Yuming Jiang, Yuanhan
  Zhang, Tianxing Wu, Qingyang Jin, Nattapol Chanpaisit, Yaohui Wang, Xinyuan
  Chen, Limin Wang, Dahua Lin, Yu Qiao, and Ziwei Liu.
\newblock {VBench}: Comprehensive benchmark suite for video generative models.
\newblock In \emph{Proceedings of the IEEE/CVF Conference on Computer Vision
  and Pattern Recognition}, 2024.

\bibitem[Huang et~al.(2025)Huang, Zhang, Xu, He, Yu, Dong, Ma, Chanpaisit, Si,
  Jiang, Wang, Chen, Chen, Wang, Lin, Qiao, and Liu]{huang2025vbench++}
Ziqi Huang, Fan Zhang, Xiaojie Xu, Yinan He, Jiashuo Yu, Ziyue Dong, Qianli Ma,
  Nattapol Chanpaisit, Chenyang Si, Yuming Jiang, Yaohui Wang, Xinyuan Chen,
  Ying-Cong Chen, Limin Wang, Dahua Lin, Yu Qiao, and Ziwei Liu.
\newblock {VBench++}: Comprehensive and versatile benchmark suite for video
  generative models.
\newblock \emph{IEEE Transactions on Pattern Analysis and Machine
  Intelligence}, 2025.

\bibitem[Kim et~al.(2026)Kim, Hu, Kuo, and Beerel]{MemRoPE}
Youngrae Kim, Qixin Hu, C-C~Jay Kuo, and Peter Beerel.
\newblock Memrope: Training-free infinite video generation via evolving memory
  tokens.
\newblock In \emph{European Conference on Computer Vision}, pages 244--261.
  Springer, 2026.

\bibitem[Kong et~al.(2024)Kong, Tian, Zhang, Min, Dai, Zhou, Xiong, Li, Wu,
  Zhang, et~al.]{hunyuanvideo}
Weijie Kong, Qi Tian, Zijian Zhang, Rox Min, Zuozhuo Dai, Jin Zhou, Jiangfeng
  Xiong, Xin Li, Bo Wu, Jianwei Zhang, et~al.
\newblock Hunyuanvideo: A systematic framework for large video generative
  models.
\newblock \emph{arXiv preprint arXiv:2412.03603}, 2024.

\bibitem[Li et~al.(2026)Li, Fu, Peng, Chen, Zheng, Zhao, Wang, Chen, Wang, and
  So]{FLEX}
Jia Li, Xiaomeng Fu, Xurui Peng, Weifeng Chen, Youwei Zheng, Tianyu Zhao, Jiexi
  Wang, Fangmin Chen, Xing Wang, and Hayden Kwok-Hay So.
\newblock Train short, inference long: Training-free horizon extension for
  autoregressive video generation.
\newblock \emph{arXiv preprint arXiv:2602.14027}, 2026.

\bibitem[Liu et~al.(2026)Liu, Hu, Xu, Shan, and Lu]{RollingForcing}
Kunhao Liu, Wenbo Hu, Jiale Xu, Ying Shan, and Shijian Lu.
\newblock Rolling forcing: Autoregressive long video diffusion in real time.
\newblock In \emph{International Conference on Learning Representations}, pages
  91177--91196, 2026.

\bibitem[Lu et~al.(2026)Lu, Zeng, Li, Ouyang, Wang, Cheng, Zhu, Cao, Zhang,
  Zhu, et~al.]{RewardForcing}
Yunhong Lu, Yanhong Zeng, Haobo Li, Hao Ouyang, Qiuyu Wang, Ka~Leong Cheng,
  Jiapeng Zhu, Hengyuan Cao, Zhipeng Zhang, Xing Zhu, et~al.
\newblock Reward forcing: Efficient streaming video generation with rewarded
  distribution matching distillation.
\newblock In \emph{Proceedings of the IEEE/CVF Conference on Computer Vision
  and Pattern Recognition}, pages 34385--34397, 2026.

\bibitem[Mao et~al.(2026)Mao, Rui, Ying, Zheng, Li, Chi, and
  Zhang]{PackForcing}
Xiaofeng Mao, Shaohao Rui, Kaining Ying, Bo Zheng, Chuanhao Li, Mingmin Chi,
  and Kaipeng Zhang.
\newblock Packforcing: Short video training suffices for long video sampling
  and long context inference.
\newblock In \emph{European Conference on Computer Vision}, pages 576--593.
  Springer, 2026.

\bibitem[Peebles and Xie(2023)]{DiT}
William Peebles and Saining Xie.
\newblock Scalable diffusion models with transformers.
\newblock In \emph{2023 IEEE/CVF International Conference on Computer Vision
  (ICCV)}, pages 4172--4182. IEEE, 2023.

\bibitem[Peng et~al.(2024)Peng, Quesnelle, Fan, and Shippole]{YaRN}
Bowen Peng, Jeffrey Quesnelle, Honglu Fan, and Enrico Shippole.
\newblock Yarn: Efficient context window extension of large language models.
\newblock In \emph{International Conference on Learning Representations}, pages
  31932--31951, 2024.

\bibitem[Polyak et~al.(2024)Polyak, Zohar, Brown, Tjandra, Sinha, Lee, Vyas,
  Shi, Ma, Chuang, et~al.]{MovieGen}
Adam Polyak, Amit Zohar, Andrew Brown, Andros Tjandra, Animesh Sinha, Ann Lee,
  Apoorv Vyas, Bowen Shi, Chih-Yao Ma, Ching-Yao Chuang, et~al.
\newblock Movie gen: A cast of media foundation models.
\newblock \emph{arXiv preprint arXiv:2410.13720}, 2024.

\bibitem[Radford et~al.(2018)Radford, Narasimhan, Salimans, Sutskever,
  et~al.]{GPT-1}
Alec Radford, Karthik Narasimhan, Tim Salimans, Ilya Sutskever, et~al.
\newblock Improving language understanding by generative pre-training.
\newblock 2018.

\bibitem[Ronneberger et~al.(2015)Ronneberger, Fischer, and Brox]{UNet}
Olaf Ronneberger, Philipp Fischer, and Thomas Brox.
\newblock U-net: Convolutional networks for biomedical image segmentation.
\newblock In \emph{International Conference on Medical image computing and
  computer-assisted intervention}, pages 234--241. Springer, 2015.

\bibitem[Ruhe et~al.(2024)Ruhe, Heek, Salimans, and
  Hoogeboom]{RollingDiffusion}
David Ruhe, Jonathan Heek, Tim Salimans, and Emiel Hoogeboom.
\newblock Rolling diffusion models.
\newblock \emph{arXiv preprint arXiv:2402.09470}, 2024.

\bibitem[Seedance et~al.(2026)Seedance, Chen, Chen, Chen, Chen, Chen, Chen,
  Cheng, Cheng, Cheng, et~al.]{Seedance2.0}
Team Seedance, De Chen, Liyang Chen, Xin Chen, Ying Chen, Zhuo Chen, Zhuowei
  Chen, Feng Cheng, Tianheng Cheng, Yufeng Cheng, et~al.
\newblock Seedance 2.0: Advancing video generation for world complexity.
\newblock \emph{arXiv preprint arXiv:2604.14148}, 2026.

\bibitem[Shaw et~al.(2018)Shaw, Uszkoreit, and
  Vaswani]{shaw-Relative-Position-Representations}
Peter Shaw, Jakob Uszkoreit, and Ashish Vaswani.
\newblock Self-attention with relative position representations.
\newblock In \emph{Proceedings of the 2018 Conference of the North American
  Chapter of the Association for Computational Linguistics: Human Language
  Technologies, Volume 2 (Short Papers)}, pages 464--468, 2018.

\bibitem[Shin et~al.(2026)Shin, Li, Zhang, Zhu, Park, Shechtman, and
  Huang]{MotionStream}
Joonghyuk Shin, Zhengqi Li, Richard Zhang, Jun-Yan Zhu, Jaesik Park, Eli
  Shechtman, and Xun Huang.
\newblock Motionstream: Real-time video generation with interactive motion
  controls.
\newblock In \emph{International Conference on Learning Representations}, pages
  7381--7406, 2026.

\bibitem[Su et~al.(2024)Su, Ahmed, Lu, Pan, Bo, and Liu]{RoPE}
Jianlin Su, Murtadha Ahmed, Yu Lu, Shengfeng Pan, Wen Bo, and Yunfeng Liu.
\newblock Roformer: Enhanced transformer with rotary position embedding.
\newblock \emph{Neurocomputing}, 568:\penalty0 127063, 2024.

\bibitem[Team et~al.(2025)Team, Cai, Huang, Kang, Li, Liang, Ma, Ren, Wei, Xie,
  et~al.]{longcat-video}
Meituan~LongCat Team, Xunliang Cai, Qilong Huang, Zhuoliang Kang, Hongyu Li,
  Shijun Liang, Liya Ma, Siyu Ren, Xiaoming Wei, Rixu Xie, et~al.
\newblock Longcat-video technical report, 2025.
\newblock \emph{URL https://arxiv.org/abs/2510.22200}, 2025.

\bibitem[Tian et~al.(2026)Tian, Wang, Yu, and Zhang]{HeadForcing}
Jiahao Tian, Yiwei Wang, Gang Yu, and Chi Zhang.
\newblock Head forcing: Long autoregressive video generation via head
  heterogeneity.
\newblock \emph{arXiv preprint arXiv:2605.14487}, 2026.

\bibitem[Vaswani et~al.(2017)Vaswani, Shazeer, Parmar, Uszkoreit, Jones, Gomez,
  Kaiser, and Polosukhin]{AttentionIsAllYouNeed}
Ashish Vaswani, Noam Shazeer, Niki Parmar, Jakob Uszkoreit, Llion Jones,
  Aidan~N Gomez, {\L}ukasz Kaiser, and Illia Polosukhin.
\newblock Attention is all you need.
\newblock \emph{Advances in neural information processing systems}, 30, 2017.

\bibitem[Wan et~al.(2025)Wan, Wang, Ai, Wen, Mao, Xie, Chen, Yu, Zhao, Yang,
  et~al.]{wan2.1}
Team Wan, Ang Wang, Baole Ai, Bin Wen, Chaojie Mao, Chen-Wei Xie, Di Chen,
  Feiwu Yu, Haiming Zhao, Jianxiao Yang, et~al.
\newblock Wan: Open and advanced large-scale video generative models.
\newblock \emph{arXiv preprint arXiv:2503.20314}, 2025.

\bibitem[Wu et~al.(2026)Wu, Feng, Zhang, Qin, Li, Fan, Liu, An, Huang, Xu,
  et~al.]{EchoForcing}
Mingqiang Wu, Weilun Feng, Zhefeng Zhang, Haotong Qin, Yuqi Li, Guoxin Fan,
  Xiaokun Liu, Zhulin An, Libo Huang, Yongjun Xu, et~al.
\newblock Echo-forcing: A scene memory framework for interactive long video
  generation.
\newblock \emph{arXiv preprint arXiv:2605.16003}, 2026.

\bibitem[Xiao et~al.(2024)Xiao, Tian, Chen, Han, and Lewis]{StreamingLLM}
Guangxuan Xiao, Yuandong Tian, Beidi Chen, Song Han, and Mike Lewis.
\newblock Efficient streaming language models with attention sinks.
\newblock In \emph{International Conference on Learning Representations}, pages
  21875--21895, 2024.

\bibitem[Yang et~al.(2025{\natexlab{a}})Yang, Huang, Chu, Xiao, Zhao, Wang, Li,
  Xie, Chen, Lu, et~al.]{longlive}
Shuai Yang, Wei Huang, Ruihang Chu, Yicheng Xiao, Yuyang Zhao, Xianbang Wang,
  Muyang Li, Enze Xie, Yingcong Chen, Yao Lu, et~al.
\newblock Longlive: Real-time interactive long video generation.
\newblock \emph{arXiv preprint arXiv:2509.22622}, 2025{\natexlab{a}}.

\bibitem[Yang et~al.(2026)Yang, Zhang, Huang, Chen, Wu, He, Cai, Li, and
  Jiang]{AnchorForcing}
Yang Yang, Tianyi Zhang, Wei Huang, Jinwei Chen, Boxi Wu, Xiaofei He, Deng Cai,
  Bo Li, and Peng-Tao Jiang.
\newblock Anchor forcing: Anchor memory and tri-region rope for interactive
  streaming video diffusion.
\newblock \emph{arXiv preprint arXiv:2603.13405}, 2026.

\bibitem[Yang et~al.(2025{\natexlab{b}})Yang, Teng, Zheng, Ding, Huang, Xu,
  Yang, Hong, Zhang, Feng, et~al.]{cogvideox}
Zhuoyi Yang, Jiayan Teng, Wendi Zheng, Ming Ding, Shiyu Huang, Jiazheng Xu,
  Yuanming Yang, Wenyi Hong, Xiaohan Zhang, Guanyu Feng, et~al.
\newblock Cogvideox: Text-to-video diffusion models with an expert transformer.
\newblock In \emph{International Conference on Learning Representations}, pages
  83048--83077, 2025{\natexlab{b}}.

\bibitem[Ye et~al.(2026)Ye, Cui, Zhao, Wei, and Zhang]{dysink}
Bo Ye, Xinyu Cui, Jian Zhao, Tong Wei, and Min-Ling Zhang.
\newblock Dysink: Dynamic frame sinks for autoregressive long video generation.
\newblock \emph{arXiv preprint arXiv:2605.21028}, 2026.

\bibitem[Yesiltepe et~al.(2026)Yesiltepe, Meral, Akan, Oktay, and
  Yanardag]{InfinityRoPE}
Hidir Yesiltepe, Tuna Meral, Adil~Kaan Akan, Kaan Oktay, and Pinar Yanardag.
\newblock Infinity-rope: Action-controllable infinite video generation emerges
  from autoregressive self-rollout.
\newblock In \emph{Proceedings of the IEEE/CVF Conference on Computer Vision
  and Pattern Recognition}, pages 40256--40265, 2026.

\bibitem[Yi et~al.(2025)Yi, Jang, Cho, Nam, Yoon, and Kim]{DeepForcing}
Jung Yi, Wooseok Jang, Paul~Hyunbin Cho, Jisu Nam, Heeji Yoon, and Seungryong
  Kim.
\newblock Deep forcing: Training-free long video generation with deep sink and
  participative compression.
\newblock \emph{arXiv preprint arXiv:2512.05081}, 2025.

\bibitem[Yin et~al.(2024{\natexlab{a}})Yin, Gharbi, Park, Zhang, Shechtman,
  Durand, and Freeman]{DMD2}
Tianwei Yin, Micha{\"e}l Gharbi, Taesung Park, Richard Zhang, Eli Shechtman,
  Fredo Durand, and William~T Freeman.
\newblock Improved distribution matching distillation for fast image synthesis.
\newblock \emph{Advances in neural information processing systems},
  37:\penalty0 47455--47487, 2024{\natexlab{a}}.

\bibitem[Yin et~al.(2024{\natexlab{b}})Yin, Gharbi, Zhang, Shechtman, Durand,
  Freeman, and Park]{DMD}
Tianwei Yin, Micha{\"e}l Gharbi, Richard Zhang, Eli Shechtman, Fredo Durand,
  William~T Freeman, and Taesung Park.
\newblock One-step diffusion with distribution matching distillation.
\newblock In \emph{2024 IEEE/CVF Conference on Computer Vision and Pattern
  Recognition (CVPR)}, pages 6613--6623. IEEE, 2024{\natexlab{b}}.

\bibitem[Yin et~al.(2025)Yin, Zhang, Zhang, Freeman, Durand, Shechtman, and
  Huang]{CausVid}
Tianwei Yin, Qiang Zhang, Richard Zhang, William~T Freeman, Fredo Durand, Eli
  Shechtman, and Xun Huang.
\newblock From slow bidirectional to fast autoregressive video diffusion
  models.
\newblock In \emph{2025 IEEE/CVF Conference on Computer Vision and Pattern
  Recognition (CVPR)}, pages 22963--22974. IEEE, 2025.

\bibitem[Yuan et~al.(2026)Yuan, Yin, Li, Huang, Yang, and Yuan]{helios}
Shenghai Yuan, Yuanyang Yin, Zongjian Li, Xinwei Huang, Xiao Yang, and Li Yuan.
\newblock Helios: Real real-time long video generation model.
\newblock \emph{arXiv preprint arXiv:2603.04379}, 2026.

\bibitem[Zhao et~al.(2025)Zhao, He, Chen, Zhu, Li, and Zhu]{RIFLEx}
Min Zhao, Guande He, Yixiao Chen, Hongzhou Zhu, Chongxuan Li, and Jun Zhu.
\newblock Riflex: A free lunch for length extrapolation in video diffusion
  transformers.
\newblock \emph{arXiv preprint arXiv:2502.15894}, 2025.

\bibitem[Zhao et~al.(2026)Zhao, Lu, Liu, Song, Deng, and Patras]{RelaxForcing}
Zengqun Zhao, Yanzuo Lu, Ziquan Liu, Jifei Song, Jiankang Deng, and Ioannis
  Patras.
\newblock Relax forcing: Relaxed kv-memory for consistent long video
  generation.
\newblock \emph{arXiv preprint arXiv:2603.21366}, 2026.

\bibitem[Zhu et~al.(2026)Zhu, Zhao, He, Su, Li, and Zhu]{CausalForcing}
Hongzhou Zhu, Min Zhao, Guande He, Hang Su, Chongxuan Li, and Jun Zhu.
\newblock Causal forcing: Autoregressive diffusion distillation done right for
  high-quality real-time interactive video generation.
\newblock \emph{arXiv preprint arXiv:2602.02214}, 2026.

\end{thebibliography}

}
\end{document}